%% file: main.tex
\documentclass{article} %

\usepackage{iclr2027_conference,times}

\input{preamble.tex}

\newcommand{\corr}{\textsuperscript{\tiny\textcolor{black!60}{\faEnvelope[regular]}}}

\title{Memory as Program: Should Agents Run Their\\ Experience Instead of Rereading It?}

\author{%
  \makebox[\dimexpr\textwidth-2\tabcolsep\relax][c]{\begin{tabular}[t]{@{}c@{}}
  Tianyi Tang$^{1*}$\quad
  Yuyang Li$^{1,2*}$\quad
  Jie-Jing Shao$^{1}$\quad
  Haiyan Yin$^{1}$\corr \\[1pt]
  \normalfont\small
  $^{1}$CFAR, IAIC, A*STAR, Singapore\quad
  $^{2}$National University of Singapore \\
  \normalfont\small
  $^{*}$Equal contribution\quad \corr Corresponding author \\
  \normalfont\small\texttt{\{tang\_tianyi,yin\_haiyan\}@a-star.edu.sg} \\
  \normalfont\small\texttt{E1519922@u.nus.edu},\;
  \texttt{shjjhszs@gmail.com}
  \end{tabular}}
}

\iclrfinalcopy
\begin{document}

\maketitle

\begin{abstract}
\input{sections/abstract}
\end{abstract}

\input{sections/introduction}
\input{sections/related_works}

\input{sections/methodology}

\input{sections/experiments}
\input{sections/conclusion}

\subsection*{Ethics statement}
The experiments in this work do not involve human subjects or consequential
real-world transactions. WebArena is evaluated in sandboxed environments, and
the cross-website study is limited to no-login search and navigation tasks on
Amazon and Target. No authentication credentials or private personal data are
stored in memory. Deployment on real user accounts would require appropriate
retention and deletion controls, together with explicit authorization for
irreversible actions.

\subsection*{AI use statement}
In this work, we used generative AI tools for editing assistance, specifically grammar,
spelling, and word choice in the manuscript. We did not use generative AI tools for
research ideation, experimental design, analysis of results, or the generation of
citations. Large language models are also an object of study in this work: GPT-4o and
GPT-5 serve as the agent backbones under evaluation, as described in
Section~\ref{sec:setup}. The authors reviewed all AI-assisted
material, verified citations against their original sources and numerical
claims against the underlying experimental records, and retained
responsibility for all research, design, and interpretive decisions.

\subsection*{Acknowledgments}
This research is supported by the National Research Foundation, Singapore under
its AI Singapore Programme (AISG Award No: AISG-NMLP-2024-003), and the
National Research Foundation, Singapore and Infocomm Media Development
Authority under its Trust Tech Funding Initiative. Any opinions, findings and
conclusions or recommendations expressed in this material are those of the
author(s) and do not reflect the views of the National Research Foundation,
Singapore, the Agency for Science, Technology and Research, or the Infocomm
Media Development Authority.

\bibliography{references}
\bibliographystyle{iclr2027_conference}

\appendix
\input{sections/appendix}

\end{document}

%% file: preamble.tex
\usepackage[utf8]{inputenc} %
\usepackage[T1]{fontenc}    %
\usepackage{hyperref}       %
\usepackage{url}            %
\usepackage{booktabs}       %
\usepackage{amsfonts}       %
\usepackage{nicefrac}       %
\usepackage{microtype}      %
\usepackage{xcolor}         %
\usepackage{tcolorbox}     %
\usepackage{listings}
\tcbuselibrary{skins,breakable,listings}
\usepackage{tabularx}
\usepackage{booktabs}
\usepackage{colortbl}

\usepackage{microtype}
\usepackage{graphicx}
\usepackage{subcaption}
\usepackage{booktabs} %
\usepackage{tcolorbox} %

\usepackage{multirow}
\usepackage[table]{xcolor}
\usepackage{ifthen}
\newboolean{include-notes}
\setboolean{include-notes}{false}
\newcommand{\nb}[3]{\ifthenelse{\boolean{include-notes}}{{\colorbox{#2}{\bfseries\sffamily\scriptsize\textcolor{white}{#1}}}{\ \textcolor{#2}{\sf\small\textit{#3}}}}{}}
\usepackage{xcolor}
\usepackage[table]{xcolor}

\usepackage{mdframed}
\usepackage{enumitem}
\usepackage{fontawesome5}

\usepackage{needspace}
\usepackage{soul}
\soulregister\citep7
\soulregister\citet7
\soulregister\ref7
\soulregister\texttt1
\newenvironment{revtab}{\par\medskip\noindent\begin{minipage}{\linewidth}\centering
  \ifshowrev\captionsetup{font+={color=revblue}}\fi}{\end{minipage}\par\medskip}
\newif\ifshowrev
\showrevfalse
\definecolor{revblue}{HTML}{0000FF}
\ifshowrev
  \DeclareRobustCommand{\rev}[1]{\textcolor{revblue}{#1}}
  \newtcolorbox{revblock}{blanker, breakable, colupper=revblue,
    before skip=8pt, after skip=8pt,
    before upper={\setlength{\parskip}{5.5pt}}}
  \newcommand{\revtable}[1]{#1}
\else
  \DeclareRobustCommand{\rev}[1]{#1}
  
  \newtcolorbox{revblock}{blanker, breakable, before skip=8pt, after skip=8pt,
    before upper={\setlength{\parskip}{5.5pt}}}
  \newcommand{\revtable}[1]{#1}
\fi

\definecolor{amefail}{HTML}{B3452F}
\definecolor{ameok}{HTML}{2F6B4F}
\newtcolorbox{amerunex}[1][]{%
  enhanced, breakable,
  colback=gray!4!white, colframe=black!55,
  boxrule=0.6pt, sharp corners, rounded corners=south,
  left=4pt, right=4pt, top=3pt, bottom=3pt,
  fonttitle=\bfseries\sffamily\small, coltitle=white,
  attach boxed title to top left={yshift=-2mm, xshift=3mm},
  boxed title style={colback=black!55, sharp corners, rounded corners=northeast},
  #1}

\usepackage{amsthm}
\theoremstyle{definition}

\usepackage{amsmath}
\usepackage{amssymb}

\usepackage{pgfplots}
\usepackage{pgfplotstable}
\usepackage{tikz}
\usepackage{xcolor}
\usepackage{pifont}
\usepackage{wrapfig}
\usepackage{caption}
\usepackage{graphicx}

\pgfplotsset{compat=1.18}

\definecolor{memColor}{RGB}{216,121,103}
\definecolor{coldColor}{RGB}{83,135,94}
\definecolor{splitColor}{RGB}{85,120,190}
\definecolor{lightGrid}{RGB}{235,235,235}
\definecolor{GHeatLow}{HTML}{E7A7A3}
\definecolor{GHeatHigh}{HTML}{86BCB5}

\newcommand{\cmark}{\textcolor{coldColor!85!black}{\ding{51}}}
\newcommand{\xmark}{\textcolor{memColor!85!black}{\ding{55}}}

\newcommand{\GHeatCell}[3]{%
    \ifdim#3pt<0.5pt\relax
        \pgfmathsetmacro{\GHeatMix}{100*(0.5-#3)/0.5}%
        \edef\GHeatFill{GHeatLow!\GHeatMix!white}%
    \else
        \pgfmathsetmacro{\GHeatMix}{100*(#3-0.5)/0.5}%
        \edef\GHeatFill{GHeatHigh!\GHeatMix!white}%
    \fi
    \path[fill=\GHeatFill, draw=white, line width=0.8pt]
        ({#1-1},{-#2}) rectangle (#1,{1-#2});
    \node at ({#1-0.5},{0.5-#2})
        {\pgfmathprintnumber[
            fixed, precision=3, fixed zerofill
        ]{#3}};
}

\pgfplotsset{
  memLine/.style={
    thick,
    color=memColor,
    mark=*,
    mark size=1.35pt,
    mark options={fill=white, draw=memColor, line width=0.4pt}
  },
  coldLine/.style={
    thick,
    color=coldColor,
    mark=square*,
    mark size=1.25pt,
    mark options={fill=white, draw=coldColor, line width=0.4pt}
  },
  eLineMem/.style={
    thin,
    densely dashed,
    color=memColor!75!black,
    opacity=0.48,
    mark=none
  },
  eLineCold/.style={
    thin,
    densely dashed,
    color=coldColor!75!black,
    opacity=0.48,
    mark=none
  }
}

\newcolumntype{Y}{>{\centering\arraybackslash}X}

\tcbset{
    myskillpromptstyle/.style={
        enhanced,
        colback=gray!5!white,
        colframe=red!40!black,
        fonttitle=\bfseries\sffamily,
        coltitle=white,
        attach boxed title to top left={yshift=-2mm, xshift=2mm},
        boxed title style={colback=red!40!black, sharp corners, rounded corners=northeast},
        sharp corners,
        rounded corners=south,
        boxrule=0.8pt,
        top=4mm,
        listing only,
        listing options={
            basicstyle=\small\ttfamily,
            breaklines=true,
            keepspaces=true,
            showlines=true,
            columns=fullflexible,
            gobble=0 %
        }
    }
}

\newcommand{\AnnotateTiny}[2]{%
  \pgfplotstablegetrowsof{#1}%
  \pgfmathtruncatemacro{\LastRow}{\pgfplotsretval-1}%
  \foreach \r in {0,...,\LastRow}{%
    \pgfplotstablegetelem{\r}{x}\of{#1}\edef\xval{\pgfplotsretval}%
    \pgfplotstablegetelem{\r}{#2}\of{#1}\edef\yval{\pgfplotsretval}%
    \pgfplotstablegetelem{\r}{eval}\of{#1}\edef\evalval{\pgfplotsretval}%
    \pgfplotstablegetelem{\r}{steps}\of{#1}\edef\stepsval{\pgfplotsretval}%
    \pgfplotstablegetelem{\r}{id}\of{#1}\edef\idval{\pgfplotsretval}%

    \ifnum\evalval=1
      \def\mysym{\cmark}
    \else
      \def\mysym{\xmark}
    \fi

    \node[
      font=\tiny,
      anchor=west,
      fill=white,
      fill opacity=0.78,
      text opacity=1,
      inner sep=0.5pt
    ] at (axis cs:\xval,\yval) {\mysym\,\stepsval};

    \node[
      font=\tiny,
      anchor=north,
      text=black!70
    ] at (axis cs:\xval,0.335) {\idval};
  }%
}

%% file: sections/abstract.tex
Memory allows LLM agents to carry experience from past interactions
into new situations, where earlier successes and failures can
inform their decisions.
Yet many systems supply retrieved memories as context, leaving
their influence on action selection to the model's interpretation.
Memory used this way remains advisory, suggesting what to do
without explicitly determining action admissibility or candidate
values. 
We introduce \textbf{Memory as Program (MemAP)}, a framework that
expresses an agent's control policy through executable programs
configured by accumulated experience.
MemAP exposes memory traces through a programmable symbolic
interface, allowing executable programs to compare their decision
contexts and use the associated feedback. 
During execution, these programs retrieve transferable experience, compute return-grounded action values, and enforce admissibility constraints, using novelty to guide exploration when return support is insufficient.  
Interaction feedback updates MemAP's program state, revising
where stored experience applies and how it influences subsequent
decisions while leaving program definitions fixed.
On WebArena, MemAP achieves $61.9\%$ success with GPT-4o, outperforming the evaluated memory-based baselines in overall success, and reaches $68.7\%$ with GPT-5.
Ablations also show that executing the same experience outperforms contextual reuse and that program-state adaptation further improves success.
MemAP also better preserves transferable-precedent retrieval as memory grows, achieving twice A-MEM's Hit@5 at the largest tested scale, and reuses fixed source-site memory on held-out real-world websites with higher success and shorter successful trajectories than A-MEM.
Code is available at \url{https://github.com/MemoryAsProgram/MemAP-code}.

%% file: sections/introduction.tex
\section{Introduction}
\label{sec:introduction}

Large language model (LLM) agents use memory to carry experience
across long interaction horizons and draw on it in subsequent
decisions.
Existing systems organize this experience into consolidated
facts~\citep{chhikara2025mem0}, hierarchical working
memory~\citep{hu2024hiagent}, distilled reasoning
patterns~\citep{ouyang2025reasoningbank}, or reusable
workflows~\citep{wang2025agent}.
Although these systems differ in what they retain, experience
typically reaches action selection through a similar interface:
it is placed in context for the LLM to interpret.
These advances enrich what an agent remembers, while the effect
of that memory on its next action remains implicit in the model's
interpretation.
\textbf{Memory used this way remains context rather than control}:
it can inform a decision, but does not itself specify which actions
are admissible or how competing candidates should be valued.

Memory used as context leaves the model to determine how past
experience should guide the current decision.
Updating memory in response to feedback changes what the model
reads, but does not itself specify how its next decision should change.
Retrieval-based memory systems support such updates by revising
what is stored and recalled~\citep{chhikara2025mem0,
ouyang2025reasoningbank,xu2026amem}.
A complementary line of work gives experience a reusable procedural
form through executable tools and skills~\citep{wang2024trove,
wang2025inducing,zheng2025skillweaver,shao2026nsi}, with verification
and failure attribution supporting their refinement~\citep{
li2026skilltracer,xiang2026nesyproact}.
Our focus is not simply whether experience can be executed, but
\textbf{how accumulated experience parameterizes the decision rule}.
A memory program determines where stored evidence applies and
uses its feedback to compute action admissibility and value.
Its state can be revised as evidence accumulates, changing how
previously stored experience contributes to subsequent choices.
This makes the use of memory itself programmable, extending
adaptation from the content of experience to its role in control.

\begin{figure}[t]
    \centering
    \resizebox{\linewidth}{!}{%
        \includegraphics[height=4cm]{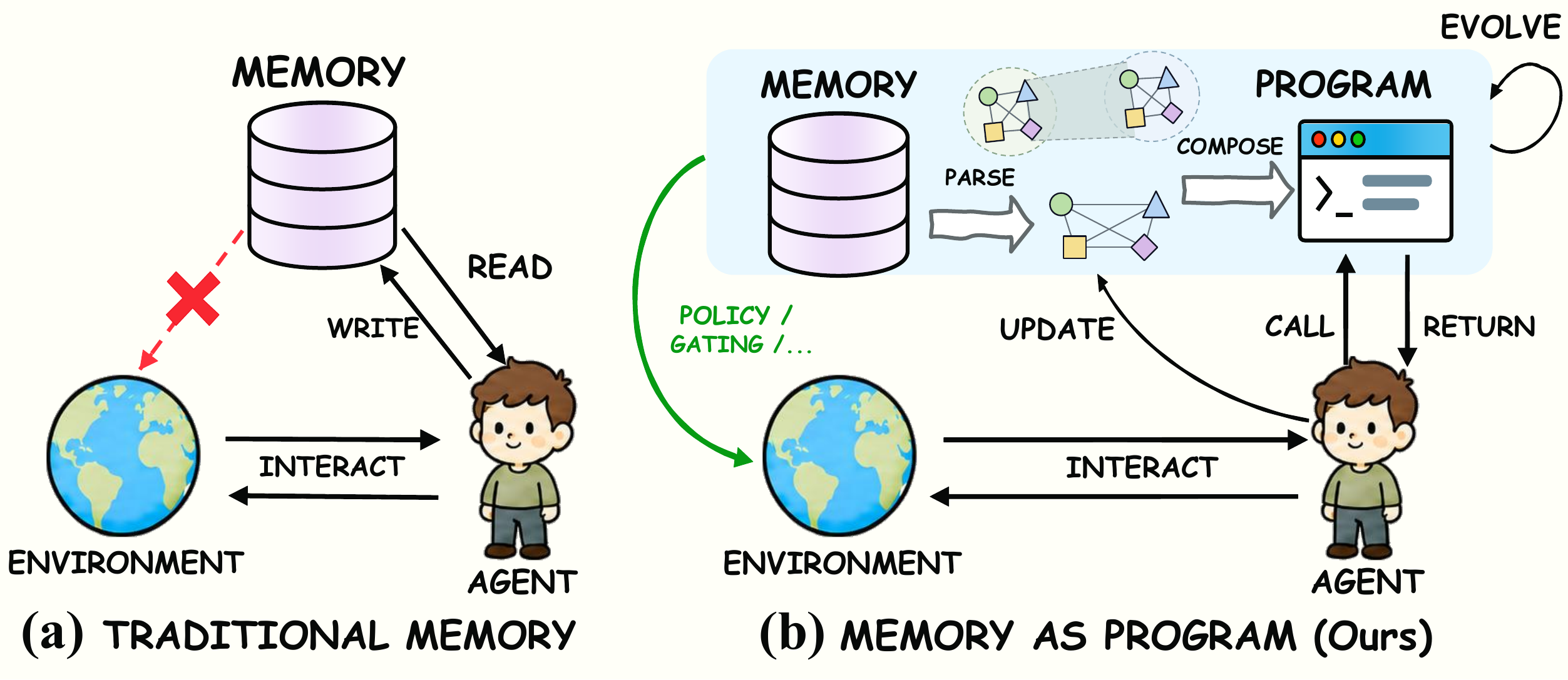}%
        \hspace{0.1cm}%
        \includegraphics[height=4cm]{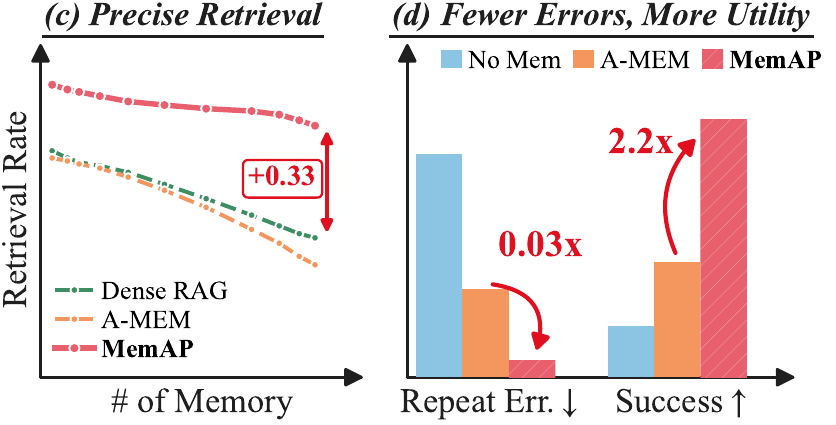}%
    }
    \vspace{-1.2em}
    \caption{\textbf{MemAP provides a programmable interface between memory and policy.}
    (a) Traditional memory is reread as \textbf{context}. (b) MemAP compiles experience into \textbf{programs} that compute action values with gates and evolve with feedback. Compared with A-MEM, MemAP (c) maintains more precise retrieval as memory grows and (d) repeats fewer failed actions while improving success.}
    \label{fig:memory_as_program}
    \vspace{-0.2in}
\end{figure}

We take this view further by treating accumulated experience as
state that parameterizes a decision program.
A programmable symbolic interface would expose memory traces as
structured records of contexts, actions, and feedback.
These records, transfer relations, and operating parameters
would form the persistent program state.
Given the current task and agent state,
functions over this state could determine which experience applies
and compute action admissibility and value.
Memory would thereby \textbf{parameterize the decision rule},
with its contribution traceable to the supporting records and
operations.
Revising this state from interaction feedback would allow its
decision effects to evolve without changing the function definitions.
Realizing this view requires an agent to construct and update
the program state from its own experience.
This raises the question:

\begin{tcolorbox}[
    enhanced,
    colback=yellow!4!white,
    colframe=black!60,
    boxrule=0.6pt,
    arc=2.5mm,
    boxsep=0mm,
    left=2mm,
    right=3mm,
    top=1.5mm,
    bottom=1.5mm,
    before skip=8pt,
    after skip=8pt,
    sidebyside,
    sidebyside align=center,
    lefthand width=11mm,
    sidebyside gap=4mm,
    segmentation style={
        draw=black!35,
        dashed,
        line width=0.4pt
    }
]
\centering
\includegraphics[
    width=11mm,
    height=12mm,
    keepaspectratio
]{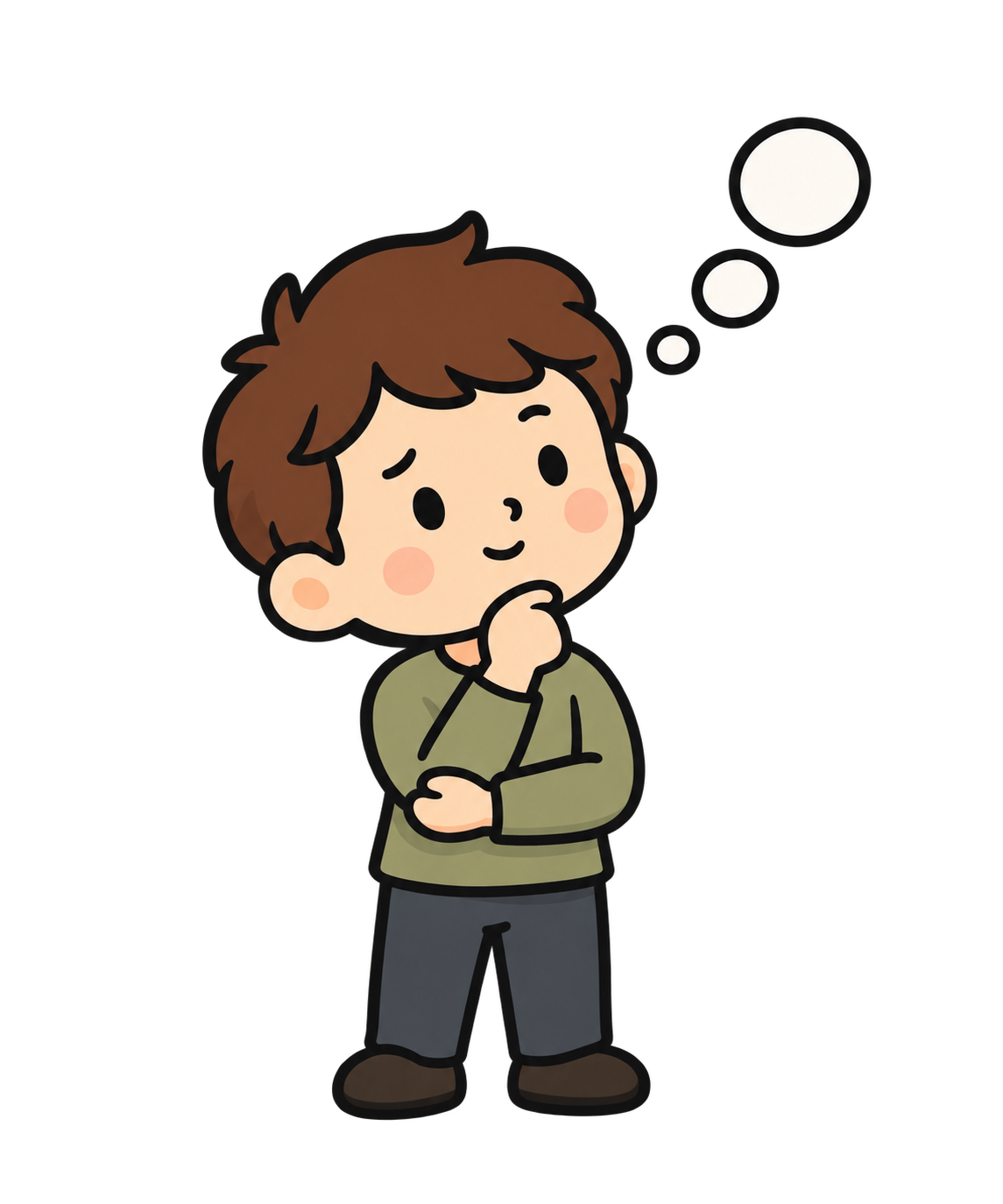}
\tcblower
How can an agent turn memory into \textbf{an evolving program}
whose execution directly shapes the decision rule through
admissibility constraints and action values? 
\end{tcolorbox}

We address this gap with \textbf{Memory as Program (MemAP)} (Fig.~\ref{fig:memory_as_program}b), which
turns accumulated experience into executable programs that directly
shape the agent's decision rule.
MemAP lifts textual interaction traces into a programmable symbolic
interface for retrieving applicable records and computing their
contributions to action selection.
\rev{Unlike a skill library, where a skill applies as a whole when its
preconditions match the current state, MemAP keeps every step as a
record and uses these records to filter and score each candidate action.}
It parameterizes explicit action-value functions with retrieved
returns and structural transferability, while admissibility checks
exclude actions marked inadmissible in the same symbolic context.
These computations \textbf{connect memory retrieval with policy
control}: the policy exploits highest-valued admissible action
when return support is sufficient and otherwise favors actions
less covered by prior experience.
The constraints and scores remain traceable to supporting records
and operations, making memory's influence on each decision explicit.
\rev{These operations draw on symbolic planning and experience-based
decision making; the contribution lies not in any single step but in
formulating retrieval, filtering, scoring, and exploration as one
executable procedure, built from the agent's own trajectories with
no domain model and no training.}

As experience accumulates, MemAP updates its program state from
interaction feedback, revising memory records, transfer relations,
and retrieval and reuse thresholds.
These updates change more than the available evidence:
they can alter where an existing record applies, how its return
contributes to action values, and when that support warrants reuse.
MemAP thus \textbf{adapts the decision role of accumulated experience}
through changes to program state, while the executable function
definitions remain fixed.
\rev{Because each exclusion is tied to the record that caused it, an
incorrect record can be traced and revised: reflection corrects
$89.5\%$ of deliberately corrupted admissibility labels within three
rounds (Appendix~\ref{subsec:poisoning}).}
The evolution ablation supports the benefit of these updates
over executing the program without further state adaptation.
These results support four contributions:

\noindent\ding{182}\hspace{0.4em}%
We introduce \textbf{Memory as Program}, a decision-making framework
whose executable functions determine action admissibility and value
from accumulated experience.

\noindent\ding{183}\hspace{0.4em}%
MemAP \textbf{couples structural retrieval with action valuation}:
transferability determines which records are retrieved and how
their returns contribute to action values, while admissibility
constraints and novelty guide selection and exploration.

\noindent\ding{184}\hspace{0.4em}%
MemAP \textbf{learns how experience is used}, updating records,
transfer relations, and decision thresholds from interaction
feedback to revise where experience applies and when it warrants
reuse, with executable function definitions held fixed.

\noindent\ding{185}\hspace{0.4em}%
Experiments show \textbf{improved task success on WebArena}
(Table~\ref{tab:web-agent-comparison}).
MemAP also outperforms A-MEM \rev{and NesyProAct} on held-out real-world websites,
with higher success and fewer steps among successful trajectories
(Table~\ref{tab:amazon_transfer}).
As memory grows, MemAP better preserves transferable-precedent
retrieval, achieving twice A-MEM's Hit@5 at the largest tested
memory size (Fig.~\ref{fig:memory_as_program}c).
\rev{Executing constraints and action values as programs adds $28.8$pp
over applying the same structured information in context
(Appendix~\ref{subsec:incontext}), and MemAP uses the fewest tokens per
solved task among the compared methods (Appendix~\ref{subsec:cost}).}

%% file: sections/related_works.tex
\section{Related Work}

\textbf{Agents for Long-Horizon Tasks.}
Long-horizon tasks require agents to continually adapt decisions over extended interactions as observations and outcomes accumulate. 
Existing systems address these challenges through different organizations
of the decision loop.
Single-agent approaches interleave reasoning and
action~\citep{yao2023react,yang2025agentoccam}, while planner--executor
architectures decompose tasks into subgoals and ground them in primitive
actions~\citep{ZhangMM0WT25,erdogan2025planandact}.
Outcome-driven training further improves action policies through
environmental feedback~\citep{qi2025webrl}.
Beyond planning and coordination, structured verification makes execution
more inspectable.
SkillTracer represents skills as attributed plan graphs to localize
failures and support targeted refinement~\citep{li2026skilltracer},
while NesyProAct checks symbolic predicates against the current state
before committing actions~\citep{xiang2026nesyproact}.
Together, these approaches improve how agents organize, execute, and
correct extended courses of action.
MemAP complements these efforts by studying how experience accumulated
across interactions can persistently influence subsequent decisions,
providing executable support for action evaluation, admissibility,
and exploration.

\textbf{Memory for LLM Agents.}
Agent memory preserves experience for reuse across decisions and tasks.
Existing approaches organize it as external
stores~\citep{chhikara2025mem0}, hierarchical working
memory~\citep{hu2024hiagent}, procedural
guidance~\citep{fang2025memp}, or distilled reasoning
patterns~\citep{ouyang2025reasoningbank,liu2025cer}.
Skill-based approaches further compile trajectories into reusable
workflows and executable
routines~\citep{wang2025agent,wang2025inducing,zheng2025skillweaver}.
Structured memory captures relationships among experiences:
A-MEM maintains interconnected memory notes~\citep{xu2026amem},
while G-Memory organizes insights, queries, and interaction trajectories
through hierarchical graphs~\citep{gmemory}.
Beyond updating stored content, MemEvolve adapts the memory architecture
itself by evolving programmatic implementations of encoding, storage,
retrieval, and management~\citep{memevolve}.
These studies advance the representation, retrieval, reuse, and evolution
of agent experience.
MemAP focuses on the executable interface between stored experience
and decision making.
It constructs programs from parsed memory representations, using
structural queries, evidence-based scoring, and constraint checking
to govern action selection.
Execution feedback subsequently updates the experience and revises
how it is applied in later tasks.

\textbf{\rev{Symbolic Planning and Experience-Based Decision Making.}}
\rev{Each operation on MemAP's path from memory to action has precedents
outside agent memory. Classical planners apply an action only when its
symbolic preconditions hold in the current state~\citep{fikes1971strips},
and shielding blocks actions that violate a specification before they are
executed~\citep{alshiekh2018safe}. Case-based reasoning retrieves past cases
by their similarity to the current problem and reuses their
solutions~\citep{aamodt1994cbr}, episodic control values actions by the
returns recorded for similar past states~\citep{blundell2016episodic}, and
count-based exploration directs the agent towards rarely tried
actions~\citep{bellemare2016unifying}. MemAP does not claim any of these
operations individually. It composes them into an executable procedure,
retrieve, filter, score, and explore, that turns an LLM agent's experience
from text to be reread into programs. The symbols, admissibility labels,
and transfer relations these programs operate on are induced from the
agent's own trajectories rather than specified in a domain model, and the
returns are kept as explicit records rather than in a trained value
function; all are revised as experience accumulates, without training
(\S\ref{sec:learning}).}

%% file: sections/methodology.tex
\section{Methodology}

\begin{figure}[t]
  \centering
  \includegraphics[width=\linewidth]{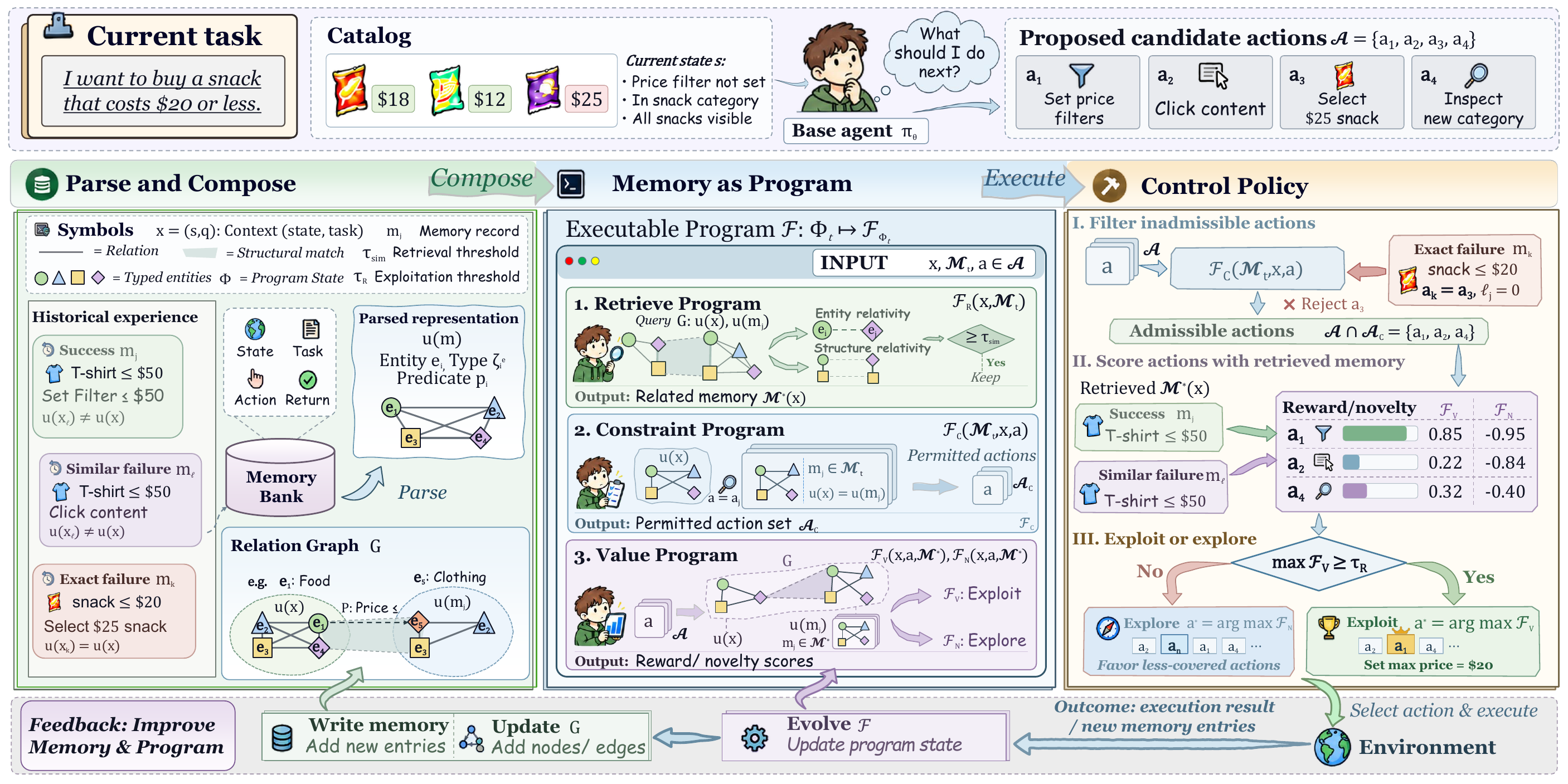}
  \caption{\textbf{MemAP turns accumulated experience into an executable
  decision rule.}
  \textbf{(1) Compose:} records become typed structures and
transfer relations. \textbf{(2) Execute:} retrieval, constraint, and value
programs filter and score actions; novelty guides selection when evidence is
insufficient. \textbf{(3) Evolve:} interaction feedback updates memory and
program state.}
  \label{fig:memap_framework}
\end{figure}

We consider an agent that completes a natural-language query $q$ through
sequential interaction with an environment using a base policy $\pi_\theta$.
At step $t$, the agent forms a state $s_t$ from its interaction history,
executes an action $a_t$, and stores the resulting interaction, including its
return $r_t$, in a memory bank $\mathcal{M}_t$. MemAP defines how transferable experience re-enters decisions by exposing it through
a programmable symbolic interface rather than rereading it as context. Figure~\ref{fig:memap_framework} presents
an overview of MemAP, from accumulated experience to program-induced
policy and program evolution.

\subsection{Memory as Program: From Experience to Decision Rules}\label{sec:problem_formulation}

We introduce MemAP to make accumulated experience explicit in action
selection. Given decision context $x_t$ extracted from $s_t$ and $q$, MemAP maps evidence
to a memory-parameterized decision rule through executable functions. We
formalize this decision-time interface as \emph{Memory as Program}.
\definecolor{memapdefinitionblue}{RGB}{31,78,121}
\refstepcounter{definition}
\label{def:memory_program}
\begin{tcolorbox}[
  enhanced jigsaw,
  breakable,
  colback=memapdefinitionblue!4!white,
  colframe=memapdefinitionblue!82!black,
  colbacktitle=memapdefinitionblue,
  coltitle=white,
  title={Definition~\thedefinition\hspace{0.65em}Memory as Program},
  fonttitle=\scriptsize\bfseries,
  boxrule=0.8pt,
  arc=4pt,
  left=7pt,
  right=7pt,
  top=6pt,
  bottom=4pt,
  before skip=9pt,
  after skip=9pt,
  attach boxed title to top left={xshift=12pt,yshift=-2.6mm},
  boxed title style={
    colback=memapdefinitionblue,
    colframe=memapdefinitionblue,
    boxrule=0pt,
    arc=2pt,
    left=6pt,
    right=6pt,
    top=2pt,
    bottom=2pt
  }
]
Given accumulated memory $\mathcal{M}_t$, a memory program is a family of
executable functions $\mathcal{F}_{\Phi_t}$ configured by an agent-maintained
program state $\Phi_t$ that governs how $\mathcal{M}_t$ is queried and applied.
For a base policy $\pi_\theta$ and decision context $x_t$, program execution is
defined by
\begin{equation}
\label{eq:memory_program}
\underbrace{
\Phi_t
\longmapsto
\mathcal{F}_{\Phi_t}
}_{\text{program state configures executable function family}}
\qquad\Longrightarrow\qquad
\underbrace{
\mathcal{F}_{\Phi_t}:
(x_t,\pi_\theta)
\longmapsto
\pi_{\theta,\Phi_t}(\cdot\mid x_t)
}_{\text{program execution induces the decision rule}} .
\end{equation}
Accumulated experience enters action selection through these
executable functions, each with a defined effect on the
decision rule. As experience accumulates, execution feedback updates
$\Phi_t$, so that the functions applied in subsequent decisions are
instantiated from the updated state.
\end{tcolorbox}

Here, $m$ denotes a memory record and $u(m)$ its symbolic representation in the
programmable interface. In context-based systems, retrieved records enter the
policy as context, so their effect on action selection depends on in-context
interpretation. MemAP instead executes $\mathcal{F}_{\Phi_t}$ over $u(m)$,
retrieving structurally transferable records, applying associated constraints
to determine admissibility, and using interaction returns to parameterize
action values. Because these functions share an interface and their outputs
remain linked to the records from which they are computed, memory-induced
control is \textbf{explicit, composable, and auditable}. As evidence
accumulates, interaction feedback updates $\Phi_t$ to revise evidence transfer,
return-grounded valuation, and active constraints. Memory therefore enters the
policy as {executable decision logic that is revised through
interaction}.

\subsection{Programmable Memory Interface}
\label{sec:memory}
We construct a programmable memory interface that maps accumulated interaction
traces into structured objects that executable functions can query and compare.
At step $t$, the memory bank contains $N_t$ records,
$\mathcal{M}_t=
\{m_i=\langle s_i,q_i,a_i,r_i,\ell_i\rangle\}_{i=1}^{N_t}$.
Each record associates a decision context $(s_i,q_i)$ and executed action
$a_i$ with its feedback return $r_i$ and a feedback-derived
admissibility label $\ell_i\in\{0,1\}$.
Each record thus preserves both the conditions under which experience may
transfer and the feedback that governs its decision-time effect.

\paragraph{Programmable representation.}
The parser $u$ maps a decision context $(s_i,q_i)$ to a typed
relational representation in $\mathcal{U}$.
For a memory record $m_i$, we write $u(m_i)\equiv u(s_i,q_i)$,
where $(s_i,q_i)$ is its stored context; the same parser applies
to the current context $x_t$.
Each representation contains entities and relations annotated
with types and predicates:
\begin{equation}
\label{eq:memory_representation}
u(m)=
\Big\langle
\{(e_i,\zeta_i^e,p_i)\}_{i=1}^{N_m},\;
\{(e_i,e_j,\zeta_{ij}^r,p_{ij})\}_{(i,j)}
\Big\rangle,
\end{equation}
where $e_i$ identifies an entity, $\zeta_i^e$ and $\zeta_{ij}^r$
are entity and relation types from the shared vocabulary
$\mathcal{Z}$, and $p_i,p_{ij}\subseteq\mathcal{P}$ are sets of
predicate annotations.
The feedback-derived return $r_i$ and admissibility label $\ell_i$
remain attributes of $m_i$, separate from its parsed representation.
Matching symbolic contexts scope the applicability of admissibility
checks.

MemAP maintains a transferability graph $\mathsf{G}$, expressed
at the query interface over parsed contexts:
\begin{equation}
\label{eq:memory_graph}
\mathsf{G}=(\mathcal{V},\mathcal{E}),
\qquad
\mathcal{V}\subseteq\mathcal{U},
\qquad
\mathcal{E}:\mathcal{V}\times\mathcal{V}\rightarrow[0,1].
\end{equation}
Here $\mathcal{V}$ contains parsed contexts; unseen contexts are
added before their first query, with fixed initial weights assigned to
new connections. $\mathcal{E}$ assigns directed transferability
weights revised through interaction feedback.
Specifically, $\mathcal{E}(u(m_j),u(m_i))$ measures transferability
from $m_j$ to $m_i$ based on their symbolic structure, giving
$\sigma_{\mathsf{G}}(m_i,m_j)
=\mathcal{E}(u(m_j),u(m_i))$.
These scores govern retrieval and weight stored returns in action
evaluation. Together with the retrieval and exploitation thresholds,
$\mathcal{M}_t$ and $\mathsf{G}$ form the program state $\Phi_t$
that configures the executable functions $\mathcal{F}_{\Phi_t}$.
Here $t$ indexes decision steps, while $k$ indexes trajectory-level
updates in the evolution formulation.

\subsection{Program Execution and Memory-Induced Control}\label{sec:programmatic}
MemAP bridges stored experience and action selection by composing retrieval,
constraint, value, and novelty functions into an executable decision rule.
For the current decision, we define the context as $x\triangleq(s,q)$,
where $s$ is the current state and $q$ is the task query.
For each stored experience $m_j=\langle s_j,q_j,a_j,r_j,\ell_j\rangle$,
its corresponding decision context is $x_j\triangleq(s_j,q_j)$.

\textbf{Retrieval program.}
The retrieval program \(\mathcal{F}_{R}\) identifies past experiences
transferable to the current decision.
Given the current context \(x\) and memory bank \(\mathcal{M}_t\),
it evaluates each record's transferability and returns the retrieved
memory set \(\mathcal{M}^{*}(x)=\mathcal{F}_{R}(x,\mathcal{M}_t)\):
\begin{equation}
\label{eq:retrieve}
\mathcal{F}_{R}(x,\mathcal{M}_t)
=
\left\{
m_j\in\mathcal{M}_t
\;\middle|\;
\sigma_G(x,m_j)\ge\tau_{\mathrm{sim}}
\right\}.
\end{equation}
Here \(\tau_{\mathrm{sim}}\) is the minimum transferability score required
for a record to enter \(\mathcal{M}^{*}(x)\).
The selected records provide the evidence used by the subsequent
value programs to evaluate candidate actions.

\textbf{Constraint program.}
The constraint program $\mathcal{F}_{C}$ filters candidate actions proposed
by the base policy $\pi_\theta$, excluding actions marked inadmissible under
an identical symbolic context. 
It takes the memory bank \(\mathcal{M}_t\), current context \(x\),
and a candidate action \(a_i\) as input and returns a binary
admissibility indicator.
We sample \(k\) candidate actions \(a_i\sim\pi_\theta(\cdot\mid x)\)
to form \(\mathcal{A}_k=\{a_i\}_{i=1}^{k}\), and retain the admissible
candidates:
\begin{equation}
\label{eq:constraint_program}
\mathcal{F}_{C}(\mathcal{M}_t,x,a_i)
=
\prod_{\substack{
m_j\in\mathcal{M}_{t,a_i}\\
u(x_j)=u(x)
}} \ell_j,
\qquad
\mathcal{A}_C(\mathcal{M}_t,x)
=
\left\{
a_i\in\mathcal{A}_k
\;\middle|\;
\mathcal{F}_{C}(\mathcal{M}_t,x,a_i)=1
\right\},
\end{equation}
where \(\mathcal{M}_{t,a_i}=\{m_j\in\mathcal{M}_t\mid a_j=a_i\}\)
contains the records associated with action \(a_i\), with each admissibility
label scoped to the symbolic context \(u(x_j)\) in which it was obtained.
The product therefore applies only labels whose symbolic scope matches the
current context \(u(x)\). 
The output $\mathcal{F}_{C}(\mathcal{M}_t,x,a_i)$ is $0$ if any matching
record marks the action inadmissible and $1$ otherwise. 
The empty product is defined as \(1\), so candidates without matching
memories are not excluded.
The resulting set \(\mathcal{A}_C(\mathcal{M}_t,x)\subseteq\mathcal{A}_k\)
contains the admissible candidates. If \(\mathcal{A}_C\) is empty, MemAP requests fresh proposals
and reapplies the gate. Once a nonempty admissible set is obtained,
the control policy below determines whether to exploit or explore.

\textbf{Value programs.}
The value program $\mathcal{F}_{V}$ measures return support for exploitation,
whereas the novelty program $\mathcal{F}_{N}$ measures the absence of
transferable support for exploration. 
Both take the current context \(x\), candidate action \(a_i\),
and retrieved memory set \(\mathcal{M}^{*}(x)\) as input,
and return the scalar value and novelty scores:
\begin{equation*}
\label{eq:value_programs}
\mathcal{F}_{V}(x,a_i,\mathcal{M}^{*})
\!=\!
\frac{1}{|\mathcal{M}^{*}_{a_i}|}
\sum_{m_j\in\mathcal{M}^{*}_{a_i}}
\sigma_G(x,m_j)\,r_j,
\quad
\mathcal{F}_{N}(x,a_i,\mathcal{M}^{*})
\!=\!
-\frac{1}{|\mathcal{M}^{*}_{a_i}|}
\sum_{m_j\in\mathcal{M}^{*}_{a_i}}
\sigma_G(x,m_j).
\end{equation*}
Here \(\mathcal{M}^{*}=\mathcal{M}^{*}(x)\), and
\(\mathcal{M}^{*}_{a_i}=\{m_j\in\mathcal{M}^{*}\mid a_j=a_i\}\)
contains the retrieved memories associated with action \(a_i\).
The value score \(\mathcal{F}_{V}\) averages the similarity-weighted interaction returns, while the
novelty score is the negative mean transferability of the available
precedents. By convention, both scores are zero when
$\mathcal{M}^{*}_{a_i}=\varnothing$, leaving an uncovered action unsupported
for exploitation but available to novelty-guided exploration.

\textbf{Control policy.}
The policy selects among admissible candidates using value and
novelty scores:
\begin{equation*}
\label{eq:decide}
a^{*}=
\begin{cases}
\displaystyle
\operatorname*{arg\,max}_{a_i\in\mathcal{A}_C(\mathcal{M}_t,x)}
\mathcal{F}_{V}\!\left(x,a_i,\mathcal{M}^{*}(x)\right),
&
\displaystyle
\max_{a_i\in\mathcal{A}_C(\mathcal{M}_t,x)}
\mathcal{F}_{V}\!\left(x,a_i,\mathcal{M}^{*}(x)\right)
\geq\tau_R
\quad\text{(exploitation)},
\\[8pt]
\displaystyle
\operatorname*{arg\,max}_{a_i\in\mathcal{A}_C(\mathcal{M}_t,x)}
\mathcal{F}_{N}\!\left(x,a_i,\mathcal{M}^{*}(x)\right),
&
\qquad \qquad \text{otherwise}\quad\text{(exploration)}.
\end{cases}
\end{equation*}
\(\tau_R>0\) is the minimum return support for exploitation.
MemAP selects the admissible action with highest return \(\mathcal{F}_{V}\) 
when the threshold is met; otherwise, it selects the one with 
highest novelty \(\mathcal{F}_{N}\).

\subsection{Program Evolution from Interaction Feedback}\label{sec:learning}

With the evaluation rules in \S\ref{sec:programmatic} fixed, MemAP
adapts its program state at update round \(k\):
\begin{equation}
\label{eq:program_state}
\Phi_k\triangleq
(\mathcal{M}_k,\mathsf{G}_k,\tau_{\mathrm{sim},k},\tau_{R,k}).
\end{equation}
After each trajectory, the reflection agent updates this state using
the interaction trace, retrieved memories, and execution feedback:
\begin{equation}
\label{eq:reflection}
\Phi_{k+1}
=
\operatorname{Reflect}_{\mathrm{LLM}}\!\left(
\Phi_k,\,
\bigl\{(x_t,\mathcal{M}^{*}_k(x_t),a_t)\bigr\}_{t=1}^{T},\,R
\right).
\end{equation}
Here \(k\) indexes trajectory-level update rounds, \(T\) is the number
of decision steps, and \(R\) contains observed action outcomes and
the task-level result.
Using this feedback together with recorded observations and tool
responses, the reflection agent assigns or revises record-level
returns \(r_i\) and admissibility labels \(\ell_i\).
These are agent-assigned assessments, with admissibility evaluated
within the corresponding symbolic context using local execution evidence.

During execution, query-time registration expands the graph as
\(\mathcal{V}_{k+1}=\mathcal{V}_k\cup\{u(x_t)\}_{t=1}^{T}\).
After the trajectory, reflection writes or revises memory records
and updates the weights of existing graph connections.
Reflection also adjusts \(\tau_{\mathrm{sim},k}\) and \(\tau_{R,k}\),
which govern retrieval eligibility and the value support required
for exploitation, respectively.
The next trajectory runs under \(\Phi_{k+1}\), while the executable
function definitions remain unchanged.
\rev{At the end of a task, reflection receives the candidates rejected
by $\mathcal{F}_{C}$ together with the records that rejected them, and
revises a record when it conflicts with the stored observations.
A constraint thus binds at each decision yet remains defeasible
(Appendix~\ref{subsec:poisoning}).}

%% file: sections/experiments.tex
\pgfplotstableread[col sep=comma]{
x,id,eval,steps,R,E
1,S1,1,8,0.82,0.78
2,S2,0,9,0.78,0.74
3,S3,1,7,0.74,0.71
4,S4,1,6,0.70,0.68
5,S5,1,5,0.67,0.65
6,T1,1,5,0.65,0.63
7,T2,1,4,0.62,0.60
8,T3,0,7,0.59,0.57
9,T4,1,4,0.57,0.55
10,T5,1,3,0.55,0.53
}\TopReuse

\pgfplotstableread[col sep=comma]{
x,id,eval,steps,R,E
6,T1,0,10,0.53,0.50
7,T2,0,9,0.50,0.48
8,T3,1,7,0.48,0.46
9,T4,1,6,0.46,0.44
10,T5,1,5,0.44,0.42
}\oCold

\pgfplotstableread[col sep=comma]{
x,id,eval,steps,R,E
1,S1,1,7,0.80,0.77
2,S2,1,6,0.76,0.73
3,S3,0,8,0.72,0.69
4,S4,1,6,0.69,0.66
5,S5,1,5,0.66,0.64
6,T1,1,5,0.64,0.62
7,T2,0,7,0.61,0.58
8,T3,1,5,0.58,0.56
9,T4,1,4,0.56,0.54
10,T5,1,4,0.54,0.52
}\BottomReuse

\pgfplotstableread[col sep=comma]{
x,id,eval,steps,R,E
6,T1,0,9,0.51,0.49
7,T2,0,8,0.48,0.46
8,T3,0,7,0.46,0.44
9,T4,1,6,0.44,0.42
10,T5,1,5,0.42,0.40
}\BottomCold

\section{Experiments}

\subsection{Experimental Setup}
\label{sec:setup}

\textbf{Benchmark and Evaluation.} We assess the efficacy of MemAP on WebArena \citep{zhou2024webarenarealisticwebenvironment}, a high-fidelity benchmark comprising 812 complex tasks that simulate real-world web interactions. These tasks span five core domains: Shopping, Admin, Reddit, GitLab, and Map, and diverse cross-domain challenges. For our WebArena evaluations, task success is determined strictly by the standard WebArena evaluator, which is widely adopted in prior work such as ASI~\citep{wang2025inducing}, to ensure a fair comparison. The harness checks the environment's final state (e.g., database records, URL parameters, and DOM elements) to provide a binary success signal. We retain the same evaluator configuration across methods
evaluated in our experiments.

\textbf{Backbone LM and Agent Architecture.} We evaluate MemAP with two backbone LLMs: GPT-4o \citep{openai2024gpt4o} for standard comparative analysis and GPT-5 \citep{openai2025gpt5} to evaluate performance under advanced reasoning scales. We utilize the default action set $\mathcal{A}_p$ from WebArena as the foundation for our agentic control, as detailed in Appendix \ref{sec:action}, and adopt a ReAct-style \citep{yao2023react} reasoning–acting interface without additional task-specific engineering. For cross-page memory matching, action targets are compared using symbolic descriptors comprising their accessible names and local structural context. Numeric element IDs serve as page-local execution handles and are not part of these memory-matching descriptors.

\textbf{Baselines.} We benchmark MemAP against three paradigms:
(i)~\textit{Single-Agent Systems}: the ReAct baseline from \citep{zhou2024webarenarealisticwebenvironment}, Branch-and-Browse~\citep{he2025branchnbrowse}, Plan-MCTS~\citep{zhang2026planmcts}, AgentOccam~\citep{yang2025agentoccam}, WebOperator~\citep{dihan2025weboperator}, and WebNavigator~\citep{zhang2026webnavigator};
(ii)~\textit{Multi-Agent Systems} (WebPilot~\citep{ZhangMM0WT25} and WALT~\citep{prabhu2026wait});
and (iii)~\textit{Memory-Augmented Agents}, spanning the three forms memory takes in current agents: trajectory-level memory (AWM~\citep{wang2025agent}, CER~\citep{liu2025cer}, A-MEM~\citep{xu2026amem}), skill-based memory, where successful trajectories are compiled into reusable sub-routines (SkillWeaver~\citep{zheng2025skillweaver}, ASI~\citep{wang2025inducing}), and neuro-symbolic memory, where experience is stored as predicates checked against the current state (NesyProAct~\citep{xiang2026nesyproact}).
This last category is the one MemAP belongs to, so it carries the comparison that isolates our contribution: what differs is not whether experience is symbolized, but whether the resulting structures execute as admissibility and value signals at decision time.
We compare MemAP with baselines using the same backbone,
GPT-4o or GPT-5, to limit differences attributable to model capacity.
We evaluate A-MEM and ASI under GPT-4o; the GPT-4o AWM results are reported by \citet{wang2025inducing}. WebDART and CER report only four and five domains, respectively, so their averages do not cover the full task split.

\begin{table*}[t]
\centering
\small
\setlength{\tabcolsep}{5.5pt}
\renewcommand{\arraystretch}{1.18}

\definecolor{headerbg}{HTML}{F3F6FA}

\definecolor{sectionbg}{HTML}{EAF1FB}
\definecolor{sectiontext}{HTML}{243447}

\definecolor{stripebg}{HTML}{FBFCFE}

\definecolor{oursbg}{HTML}{FFF4EE}
\definecolor{gptfourbg}{HTML}{F4F7FB}
\definecolor{gptfivebg}{HTML}{E6F0FF}
\definecolor{claudebg}{HTML}{F5F7FA}

\vskip 0.12in
\resizebox{0.99\textwidth}{!}{
\begin{tabular}{llccccccc}
\toprule

\rowcolor{headerbg}
\multirow{2}{*}{\textbf{Methods}}
& \multirow{2}{*}{\textbf{LLM Backbone}}
& \multicolumn{6}{c}{\textbf{Domain}}
& \multirow{2}{*}{\textbf{Avg.}} \\

\cmidrule(lr){3-8}

\rowcolor{headerbg}
&
& \textbf{Shopping}
& \textbf{Admin}
& \textbf{Reddit}
& \textbf{GitLab}
& \textbf{Map}
& \textbf{Cross}
& \\

\midrule

\rowcolor{sectionbg}
\multicolumn{9}{c}{
\textcolor{sectiontext}{
\textbf{Single-Agent Systems}
}
} \\

ReAct baseline~\citep{zhou2024webarenarealisticwebenvironment}
& \cellcolor{gptfourbg} GPT-4o
& 13.9
& 10.4
& 6.6
& 15.0
& 15.6
& 8.3
& 12.3 \\

\rowcolor{stripebg}
Tree Search~\citep{koh2024treesearch}
& \cellcolor{gptfourbg} GPT-4o
& 27.8
& 16.5
& 11.3
& 13.9
& 26.6
& 16.7
& 19.2 \\

Branch-and-Browse~\citep{he2025branchnbrowse}
& \cellcolor{gptfourbg} GPT-4o
& 34.6
& 26.4
& 50.9
& 36.7
& 46.8
& 18.8
& 35.8 \\

\rowcolor{stripebg}
API-Based Agent~\citep{song2024apiagents}
& \cellcolor{gptfourbg} GPT-4o
& 25.7
& 41.2
& 51.9
& 44.4
& 45.9
& 16.7
& 38.9 \\

Plan-MCTS~\citep{zhang2026planmcts}
& \cellcolor{gptfourbg} GPT-4o
& 43.6
& 40.5
& 54.1
& 33.7
& 24.6
& --
& 39.2 \\

\rowcolor{stripebg}
AgentOccam~\citep{yang2025agentoccam}
& \cellcolor{gptfourbg} GPT-4o
& 33.7
& 46.7
& 60.4
& 44.4
& 40.4
& 25.0
& 42.9 \\

WebDART~\citep{yang2025webdart}
& \cellcolor{gptfourbg} GPT-4o
& 36.0
& 41.2
& 67.9
& 47.2
& --
& --
& 48.1 \\

\rowcolor{stripebg}
WebOperator~\citep{dihan2025weboperator}
& \cellcolor{gptfourbg} GPT-4o
& 49.2
& 55.0
& 76.4
& 52.8
& 55.2
& 31.3
& 54.6 \\

WebNavigator~\citep{zhang2026webnavigator}
& \cellcolor{gptfourbg} GPT-4o
& 44.4
& 48.6
& 73.6
& 42.2
& 51.4
& 50.0
& 49.9 \\

\midrule

\rowcolor{sectionbg}
\multicolumn{9}{c}{
\textcolor{sectiontext}{
\textbf{Multi-Agent Systems}
}
} \\

WebPilot~\citep{ZhangMM0WT25}
& \cellcolor{gptfourbg} GPT-4o
& 36.9
& 24.7
& 65.1
& 39.4
& 33.9
& --
& 37.2 \\

\rowcolor{stripebg}
WALT~\citep{prabhu2026wait}
& \cellcolor{gptfivebg} GPT-5
& 41.2
& 56.2
& 48.5
& 57.0
& 58.7
& 20.8
& 50.1 \\

\midrule

\rowcolor{sectionbg}
\multicolumn{9}{c}{
\textcolor{sectiontext}{
\textbf{Memory-Augmented Agents}
}
} \\

A-MEM$^\dagger$~\citep{xu2026amem}
& \cellcolor{gptfourbg} GPT-4o
& 36.9
& 19.8
& 15.1
& 22.8
& 50.5
& 16.7
& 27.7 \\

\rowcolor{stripebg}
ASI$^\dagger$~\citep{wang2025inducing}
& \cellcolor{gptfourbg} GPT-4o
& 31.6
& 33.2
& 32.6
& 28.9
& 22.5
& 16.7
& 29.4 \\

SkillWeaver~\citep{zheng2025skillweaver}
& \cellcolor{gptfourbg} GPT-4o
& 27.2
& 25.8
& 50.0
& 22.2
& 33.9
& --
& 29.8 \\

\rowcolor{stripebg}
AWM~\citep{wang2025agent}
& \cellcolor{gptfourbg} GPT-4o
& 32.1
& 29.1
& 54.7
& 35.0
& 42.2
& 18.8
& 35.5 \\

CER~\citep{liu2025cer}
& \cellcolor{gptfourbg} GPT-4o
& 32.8
& 41.2
& 41.2
& 37.2
& 30.4
& --
& 36.7 \\

\rowcolor{stripebg}
NesyProAct~\citep{xiang2026nesyproact}
& \cellcolor{gptfourbg} GPT-4o
& 58.1
& 47.6
& \textbf{85.8}
& 56.7
& 55.0
& 41.7
& 58.2 \\

\midrule

\rowcolor{oursbg}
\textbf{MemAP (Ours)}
& \cellcolor{gptfourbg} GPT-4o
& 63.1
& 59.3
& 77.4
& 57.8
& 59.6
& 52.1
& 61.9 \\

\rowcolor{oursbg}
&
\cellcolor{gptfivebg} GPT-5
& \textbf{69.5}
& \textbf{68.7}
& 81.1
& \textbf{60.0}
& \textbf{75.2}
& \textbf{56.3}
& \textbf{68.7} \\

\bottomrule
\end{tabular}
}
\caption{
\textbf{Performance comparison on WebArena.}
Under the same GPT-4o backbone, memory-based closest baselines (A-MEM, AWM, CER, ASI, SkillWeaver) reach 27.7\% -- 36.7\%, while the two that operate on the candidate set reach 58.2\% and 61.9\%. MemAP gains most where experience must carry across pages, Admin by 11.7pp and Cross-site by 10.4pp over NesyProAct, where each step can be verified locally. With GPT-4o it also exceeds the GPT-5 multi-agent system WALT.
$^\dagger$Evaluated under our GPT-4o evaluation configuration; all other baseline
results are taken from the cited work under their original evaluation settings.
}

\label{tab:web-agent-comparison}

\end{table*}

\subsection{Main Results}
We present the benchmark comparison in
Table~\ref{tab:web-agent-comparison}, where MemAP achieves the highest overall
success rate \rev{among the methods evaluated under each backbone.}

\textbf{MemAP scales consistently with stronger backbones.}
We first evaluate end-to-end task success across the six WebArena domains.
As shown in Table~\ref{tab:web-agent-comparison}, MemAP achieves
\textbf{61.9\%} overall success with GPT-4o and \textbf{68.7\%} with GPT-5.
The resulting \textbf{6.8pp} improvement is shared by all six domains rather
than driven by a single category, with the largest increases on
\texttt{Map} (\textbf{+15.6pp}) and \texttt{Admin}
(\textbf{+9.4pp}). MemAP therefore continues to benefit from improvements in
the underlying policy while retaining the same executable memory mechanism.

\textbf{Executable memory substantially outperforms context and skill reuse.}
The clearest separation appears among methods that differ in how accumulated
experience re-enters the policy. Under GPT-4o and the complete six-domain
evaluation, MemAP reaches \textbf{61.9\%}, compared with
\textbf{27.7\%} for A-MEM, \textbf{29.4\%} for ASI, and
\textbf{35.5\%} for AWM. These \textbf{26.4--34.2pp} margins extend across
note-based memory, induced skills, and reusable workflows, rather than arising
from comparison with one particular memory representation. Among the two
systems in Table~\ref{tab:web-agent-comparison} that apply symbolic operations
to candidate actions, MemAP obtains the higher overall score and leads
NesyProAct in five of six domains; NesyProAct remains stronger on
\texttt{Reddit}. This boundary case is retained rather than attributed to a
mechanism not isolated by the present evaluation.
\rev{Under GPT-5 on WebArena-Lite, MemAP reaches $62.4\%$, against
$49.1\%$ for NesyProAct and $49.7\%$ for NSI~\citep{shao2026nsi}
(Appendix~\ref{subsec:nesy-gpt5}).}

\textbf{Structural retrieval remains effective as memory grows.}
We next isolate retrieval from downstream action selection by keeping the
transferable precedent in memory while enlarging the bank only with
distractors
(Figure~\ref{fig:memory_as_program}(c) in \S\ref{sec:introduction};
full protocol and confidence intervals in
Appendix~\ref{subsec:borrowability-scaling} and
Figure~\ref{fig:borrowability-scaling}).
As the library grows from $59$ to $2{,}325$ experiences, MemAP loses
$14$pp in Hit@5, compared with $29$pp for dense retrieval and $35$pp for
A-MEM. At the largest scale, MemAP is \textbf{33pp} above the dense retriever
and retains \textbf{twice} A-MEM's Hit@5. The increasing separation indicates
that the advantage is not a fixed offset at a favorable memory size: MemAP
preserves access to transferable precedents as irrelevant experience
accumulates around them.
\rev{NesyProAct, whose skills apply only when their preconditions match
the current state, stays at $0.22$--$0.23$ at every size.}

\textbf{Executable memory prevents repeated failures.}
Finally, we isolate how memory is used from how it is retrieved by giving
every method the same oracle memory at decision points where a failure has
already been recorded
(Figure~\ref{fig:memory_as_program}(d) in \S\ref{sec:introduction};
full protocol and confidence intervals in
Appendix~\ref{subsec:repeated-error} and
Table~\ref{tab:repeated-error}).
Across $62$ WebArena GitLab decision points, A-MEM, which presents the
recorded failures as textual experience, lowers the repeated-error rate from
$26.8\%$ to $10.6\%$, whereas MemAP lowers it to \textbf{0.3\%}. On the $17$
prior-conflict points, where the memory-free agent persistently prefers the
failed action, A-MEM still repeats it in $30.6\%$ of selections,
compared with \textbf{1.2\%} for MemAP. \rev{NesyProAct repeats the failure in $4.2\%$ and $15.3\%$
of selections.} The separation is largest where the
model's own preference conflicts with the record: MemAP makes a recorded
failure act on the decision rather than leaving it as advice that the policy
can override.

The experiments locate MemAP's advantage along the complete path from memory
to action. Structural retrieval keeps transferable precedents reachable as the
memory bank grows; constraint and value programs then make recorded failures
binding on action selection rather than advisory. Together with the
consistent gains across backbones in Table~\ref{tab:web-agent-comparison},
this turns accumulated experience into a scalable source of
decision-time control rather than additional context for the policy to
reinterpret.
\rev{MemAP also uses $125.1$k tokens per solved task, the lowest among the
compared methods (Appendix~\ref{subsec:cost}).}

\subsection{Cross-Website Generalization of Memory-Induced Control}

\begin{wraptable}[16]{r}{0.57\textwidth}   %
    \centering
    \vspace{-12pt}
    \small
    \setlength{\tabcolsep}{4pt}
    \renewcommand{\arraystretch}{1.15}
  \setlength{\tabcolsep}{5pt}
  \renewcommand{\arraystretch}{1.18}
  \caption{\textbf{Cross-website generalization to held-out real-world websites} (\texttt{WebArena-Lite} shopping $\rightarrow$ Amazon and Target). With source-site memory held fixed, MemAP leads on both targets, improving
success over A-MEM by \textbf{66.2\%--74.8\%} while requiring
\textbf{8.6\%--20.8\%} fewer steps on successful trajectories.}
  \label{tab:amazon_transfer}
  \begin{tabularx}{\linewidth}{
    l
    *{4}{>{\centering\arraybackslash}X}
  }
    \toprule
    \multirow{2}{*}[-0.6ex]{\textbf{Method}}
    & \multicolumn{2}{c}{\textbf{Amazon} (39 tasks)}
    & \multicolumn{2}{c}{\textbf{Target}  (36 tasks)} \\
    \cmidrule(lr){2-3} \cmidrule(lr){4-5}
    & \textbf{SR (\%$\uparrow$)}
    & \textbf{Steps $\downarrow$}
    & \textbf{SR (\%$\uparrow$)}
    & \textbf{Steps $\downarrow$} \\
    \midrule
    \rowcolor{gray!1}
    No memory & 5.1 & 15.2 & 13.9 & 16.0 \\
    \rowcolor{gray!6}
    A-MEM  & 15.4 & 14.0 & 11.1 & 15.4 \\
    \rev{NesyProAct} & \rev{12.8} & \rev{13.6} & \rev{13.9} & \rev{16.4} \\
    \rowcolor{memapdefinitionblue!11}
    \textbf{MemAP}
    & \textbf{25.6} & \textbf{12.8}
    & \textbf{19.4} & \textbf{12.2} \\
    \bottomrule 
    \addlinespace[4pt]
    
  \end{tabularx}
  \par
\rule{0pt}{8pt}
\end{wraptable}
Using GPT-4o, we evaluate whether memory acquired in WebArena-Lite Shopping remains useful
when the agent moves to a different website, rather than merely to unseen
tasks within the source environment. Table~\ref{tab:amazon_transfer} reports
performance on $39$ Amazon and $36$ Target tasks, whose layouts and interaction
structures were not encountered during source-memory construction.
MemAP achieves the highest success rate on both websites, reaching
\textbf{25.6\%} on Amazon and \textbf{19.4\%} on Target. Relative to A-MEM,
these results represent gains of \textbf{10.2pp} and \textbf{8.3pp};
relative to No memory, the gains are \textbf{20.5pp} and \textbf{5.5pp}.
\rev{The neuro-symbolic baseline NesyProAct reaches $12.8\%$ and $13.9\%$, below MemAP on both websites:
a skill is reused only when its preconditions match the current state, which holds less often on a new website.}
The direction of transfer is also informative. A-MEM improves over No memory
on Amazon but falls \textbf{2.8pp} below it on Target, whereas MemAP remains
above the no-memory agent on both websites. Access to source-site experience
alone therefore does not guarantee positive transfer.

The success gains are obtained efficiently with reduced explorations steps. 
Among successful trajectories, MemAP uses \textbf{12.8} steps on Amazon and
\textbf{12.2} on Target, respectively \textbf{1.2} and \textbf{3.2} fewer
than A-MEM. Higher success and shorter successful trajectories indicate that
the transferred memory improves action selection rather than merely extending
the search process. Across these two held-out websites, the results support
the central role of the programmable interface: prior experience remains
useful when its applicability and decision effect can be recomputed for the
new interface, rather than supplied as source-site context for the model to
reinterpret.
\rev{On the $300$ open-ended live-website tasks of
Online-Mind2Web~\citep{xue2025illusion}, where MemAP starts from an empty
memory, it reaches $32.3\%$, against $27.0\%$ for NesyProAct and $16.0\%$
for ASI (Appendix~\ref{subsec:om2w}).}

\subsection{Ablation Study}
\label{sec:ablation}
\begin{wraptable}[15]{r}{0.57\textwidth}
    \centering
    \vspace{-12pt}
    \captionsetup{
        labelfont=bf,
        singlelinecheck=false
    }

    \caption{\textbf{Controlled ablations (\texttt{WebArena-Lite}).}
    Each component contributes to task success; MemAP-Context leaves
action selection to in-context interpretation and scores 35.2pp
below full MemAP.}
    \label{tab:ablation_amem}

    \small
    \setlength{\tabcolsep}{5pt}
    \renewcommand{\arraystretch}{1.17}

    \begin{tabular*}{\linewidth}{
        @{\extracolsep{\fill}}
        l
        r
        r
        @{}
    }
        \toprule
        \textbf{Variant}
        & \textbf{SR (\%)}
        & \textbf{Drop (pp)} \\
        \midrule

        \rowcolor{memapdefinitionblue!11}
        \textbf{MemAP (Full)}
        & \textbf{57.9}
        & \textemdash \\

        \addlinespace[1pt]
        \quad w/o Programmatic Retrieval
        & 31.8
        & $\downarrow$ 26.1 \\

        \quad w/o Programmatic Scoring
        & 40.9
        & $\downarrow$ 17.0 \\

        \quad \rev{w/o Programmatic Constraint}
        & \rev{34.5}
        & \rev{$\downarrow$ 23.4} \\

        \quad w/o Programmatic Evolution
        & 33.5
        & $\downarrow$ 24.4 \\

        \addlinespace[2pt]
        \rowcolor{gray!6}
        Memory as Context
        & 22.7
        & $\downarrow$ 35.2 \\

        \rev{No memory}
        & \rev{11.5}
        & \rev{$\downarrow$ 46.4} \\

        \bottomrule
    \end{tabular*}
\end{wraptable}
We ablate MemAP on WebArena-Lite to examine the contributions of
\rev{four} key modules: structural retrieval, programmatic scoring,
\rev{programmatic constraints,} and program evolution. We replace structural retrieval with
embedding retrieval, remove candidate scoring, \rev{remove the constraint
program $\mathcal{F}_C$,} or disable
feedback-driven evolution in separate variants. In the evolution ablation, memory records continue to accumulate, while transferability weights and both decision thresholds remain fixed at their initial values throughout evaluation.
We also introduce \emph{Memory as Context (MemAP-Context)},
which supplies the accumulated experiences and candidate actions
as prompt context, with executable gating and scoring disabled.
All variants share the \texttt{gpt-4o} backbone, action space,
planner, and outer loop. Table~\ref{tab:ablation_amem} reports
the results. 
The ablations distinguish selecting transferable experience from
using it to evaluate actions: retaining either retrieval or scoring
does not recover full performance.
The evolution ablation further shows that these executable
operations benefit from updating the evidence and parameters
on which they act.

Full MemAP achieves $57.9\%$ success
(Table~\ref{tab:ablation_amem}).
\textit{(i)} \textbf{Structural retrieval contributes beyond scoring.}
Replacing it with semantic embedding retrieval lowers success
to $31.8\%$ ($-26.1$pp), with downstream scoring unchanged.
The same scoring programs thus perform differently depending on
which experience supplies their evidence, making retrieval part
of the control mechanism rather than merely a lookup step.
\textit{(ii)} \textbf{Retrieval alone does not recover the benefit
of candidate scoring.}
Retaining structural retrieval but removing candidate scoring
reduces success to $40.9\%$ ($-17.0$pp).
Selecting a transferable precedent and evaluating a current action
are distinct operations: scoring uses transferability and recorded
returns to turn retrieved experience into candidate-specific values.
\textit{(iii)} \textbf{Fixed programs benefit from state updates.}
Freezing memory records, transfer relations, and decision thresholds
while retaining retrieval and scoring lowers success to $33.5\%$
($-24.4$pp).
The gain supports program state as an effective target of adaptation,
through which new experience can revise the evidence used for action
selection and the conditions for its reuse without rewriting the
executable programs.
\rev{These updates also repair incorrect memory: when the admissibility
labels behind every critical decision are deliberately corrupted, success
recovers from $23.3\%$ to $88.3\%$ within three rounds with reflection
and stays at $6.7\%$ without it (Appendix~\ref{subsec:poisoning}).
\textit{(iv)} \textbf{Constraints and scoring are complementary.}
Removing the constraint program $\mathcal{F}_C$ lowers success to
$34.5\%$ ($-23.4$pp). Together the two programs add $30.6$pp over the
variant with neither, more than the sum of their separate gains
($13.6$pp and $7.2$pp), and a simple gate that blocks every previously
failed action on the same page reaches only $18.2\%$
(Appendix~\ref{subsec:gating-factorial}).
Without memory, the underlying policy reaches $11.5\%$, below every variant.}

MemAP-Context reaches $22.7\%$ success, $35.2$pp below full MemAP
(Table~\ref{tab:ablation_amem}).
Although experience remains available, the model must infer
its implications for action selection.
Recorded inadmissibility is no longer enforced by a gate, and
recorded returns no longer enter an explicit value computation.
Beyond changing memory format, this transfers constraint
application and candidate valuation back to in-context reasoning.
Full MemAP performs these operations explicitly, so applicable
constraints affect eligibility and supporting returns enter
candidate scores before selection.
The comparison therefore concerns how available experience is
applied, rather than whether the agent has access to it.
\rev{To separate the information from its execution, we also give the LLM
the same structured information as each program and instruct it to apply
the constraints and action values in context. With both applied in
context, success is $29.1\%$, $28.8$pp below full MemAP. Executing the
constraints as programs brings the larger gain ($29.1\%$ to $50.3\%$) and
executing the action values a smaller one ($29.1\%$ to $33.9\%$): in
context, the agent still executes an excluded action in up to $6.3\%$ of
the decisions where a constraint applies
(Appendix~\ref{subsec:incontext}).}
We further examine this distinction in a repeated-error probe,
where MemAP repeats fewer failed actions than A-MEM when both
receive the relevant failure records
(Appendix~\ref{subsec:repeated-error}).
The ablation supports the task-level benefit of executable memory
use, while the probe provides behavioral evidence that MemAP
more effectively avoids actions associated with recorded failures.
\rev{Replacing both the parser and reflection models with GPT-4o-mini
lowers success to $45.5\%$, still above every variant that removes a
component (Appendix~\ref{subsec:weak-models}).}

%% file: sections/conclusion.tex
\section{Conclusion}

We introduced Memory as Program (MemAP), a framework that gives
accumulated experience a defined computational effect on action
selection. MemAP uses executable programs to determine which records
apply to the current context, how their evidence constrains admissible
actions, and how interaction returns contribute to action-value estimates.
Experiments show improved task success across two model backbones,
retrieval resilience as memory grows, and cross-website transfer with
source-site memory held fixed. Controlled ablations show that executing
experience through gating and scoring outperforms contextual reuse,
while updating program state improves success over fixed-state execution.
These findings support the memory--policy interface as a means of
turning stored experience into explicit constraints and values that
govern action selection.

MemAP adapts its programmable interface through program state.
Interaction feedback updates memory records, transfer relations,
and retrieval and reuse thresholds, while program definitions remain
fixed. The agent can thus revise where experience applies and when
it warrants reuse without rewriting the decision procedure.
The resulting constraints and scores remain traceable to supporting
records and computations. Our evaluation focuses on web tasks,
including transfer to held-out shopping websites \rev{and open-ended
tasks on live websites}; extending the
symbolic interface to other environments remains an open direction.
\rev{An incorrect record can still exclude a valid action until
reflection revises it.}
Memory as Program makes accumulated experience part of the agent's
control policy, with an explicit computational role that can be
revised through interaction.

%% file: sections/appendix.tex
\raggedbottom
\section{Supplementary Experiment}

\subsection{Zero-Shot Generalization via Cross-Query Memory Transfer}
To evaluate whether memory acquired from earlier executions generalizes to unseen tasks, we conduct a site-level generalization study across five WebArena environments. For each site, we construct 15 independent trials by uniformly sampling a total of 150 tasks. Within each 10-task trial, the first five are executed sequentially to populate the agent's memory substrate, while the remaining five serve as a held-out target set for evaluation. 

We isolate the specific impact of this accumulated knowledge by comparing two execution paradigms on the exact same target tasks. Under the \emph{Cold Start} setting, the agent tackles the evaluation tasks \textit{tabula rasa}, without access to any previously acquired memory. In the \emph{Memory Reuse} setting, the agent is granted full access to the symbolic assets aggregated during the first five tasks. By averaging the results across all 15 trials per site (Table~\ref{tab:memory-generalization}), we report the Success Rate (SR), the number of execution steps for successful trajectories, and the average relative performance shift (Avg. $\Delta$) from the cold start baseline, providing a statistically robust measure of cross-query memory transfer.

Across the five evaluated sites, memory reuse improves mean relative success by 10.7\% and reduces success-only execution steps by 4.8\%. These results support cross-query reuse of decision-relevant experience accumulated during the source tasks.
\rev{Note that this study is measured under a different setting from the ablations in Table~\ref{tab:ablation_amem}: for each site, it reports the mean over 15 trials with five evaluation tasks each, rather than success on WebArena-Lite, so the two sets of numbers are not directly comparable. ``Cold Start'' is not a no-memory setting: the memory is empty when the evaluation tasks begin, but MemAP still builds and uses it while solving them. ``Memory Reuse'' differs only in starting from the experience accumulated on the source tasks. The no-memory reference on WebArena-Lite is $11.5\%$ (Table~\ref{tab:ablation_amem}).}

\begin{table}[h]
\centering
\caption{
\textbf{Generalization} of memory reuse across \textbf{WebArena} sites (\textbf{GPT-4o}).
For each site, we sample 10 tasks, use the first 5 to accumulate memory, and evaluate the last 5 under Cold Start and Memory Reuse. We repeat this process 15 times and report the averaged success rate (SR) and success-only execution steps. Avg. $\Delta$ denotes the relative change from Cold Start to Memory Reuse averaged across the 5 sites.
}
\label{tab:memory-generalization}
\footnotesize
\setlength{\tabcolsep}{4.2pt}
\renewcommand{\arraystretch}{0.95}
\begin{tabular}{lcccccc}
\toprule
\textbf{Metric} 
& \textbf{Shop.} 
& \textbf{Admin} 
& \textbf{Reddit} 
& \textbf{GitLab} 
& \textbf{Map} 
& \textbf{Avg. $\Delta$} \\
\midrule
Cold Step(Succ.) 
& 4.4 & 4.5 & 5.6 & 5.0 & 5.9 & -- \\
Reuse Step(Succ.) 
& 4.1 & 4.2 & 5.4 & 4.9 & 5.6 & $\downarrow$ 4.8\% \\
\midrule
Cold SR (\%) 
& 40.0 & 29.3 & 61.3 & 37.3 & 30.7 & -- \\
Reuse SR (\%) 
& 42.7 & 34.7 & 64.0 & 41.3 & 34.7 & $\uparrow$ 10.7\% \\
\bottomrule
\end{tabular}
\end{table}

\subsection{Retrieval of Borrowable Experience under Memory Growth}
\label{subsec:borrowability-scaling}

An agent that keeps every step it executes accumulates memory without bound, so the operative question is not whether a relevant experience exists in the store but whether it can still be surfaced once thousands of irrelevant ones surround it. We therefore isolate retrieval from execution and measure it directly. We first randomly sample query steps from the collected trajectories, independently of any retrieval method. For each sampled query, two human annotators\footnote{Blind to the retriever that produced each candidate; pooled and shuffled in TREC style.} identify the most \emph{borrowable} prior experience: the one whose procedure transfers to the query, even when its surface entities differ and even when its trajectory failed. Under this criterion, the borrowable experience for \textit{find the nearest McDonald's to the airport} is \textit{find the nearest Starbucks to the school}, not \textit{find the farthest McDonald's to the airport}, which shares every entity but inverts the procedure.

We then adopt a planted-gold protocol: the human-annotated gold is held in the library at every library size, and the library is grown only by adding randomly drawn distractor tasks. Any decline is thus attributable to crowding rather than to the gold being absent. The corpus comprises $2{,}605$ experience steps collected over $184$ WebArena shopping tasks; we report Hit@5 over $44$ randomly sampled and annotated queries, averaging $20$ random distractor draws per library size, with bands giving the $95\%$ bootstrap confidence interval over queries. MemAP is compared against a dense retriever (all-MiniLM-L6-v2) and against A-MEM, whose retrieval path we replay faithfully, including its link expansion.
\rev{We also include the neuro-symbolic baseline NesyProAct, which stores skills distilled from successful trajectories.}

\begin{figure}[t]
  \centering
  \revtable{\includegraphics[width=0.97\linewidth]{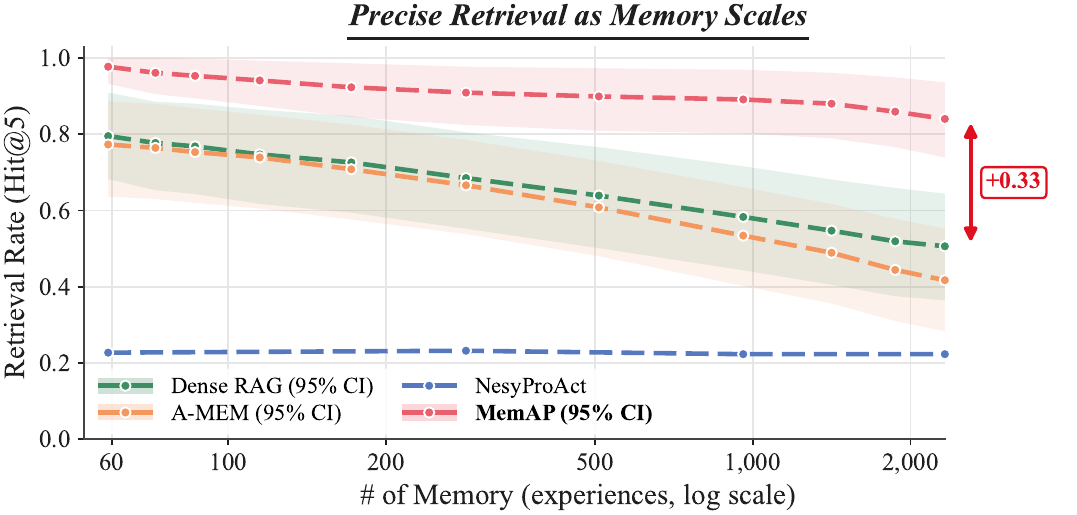}}
  \caption{Retrieval of the most borrowable experience as agent memory grows.
  The annotated gold is planted in the library at every size and only random
  distractor tasks are added, so the decline measures crowding alone. Curves are
  Hit@5 over $44$ annotated queries, averaged over $20$ distractor draws per
  size; bands are $95\%$ bootstrap confidence intervals over queries. MemAP loses
  $14$ points between $59$ and $2{,}325$ experiences, against $29$ for the dense
  retriever and $35$ for A-MEM. \rev{NesyProAct stays at $0.22$--$0.23$ at every
  size.}}
  \label{fig:borrowability-scaling}
\end{figure}

Figure~\ref{fig:borrowability-scaling} shows that \rev{MemAP, the dense retriever, and A-MEM} begin in the
same region at $59$ experiences ($0.98$, $0.80$, $0.77$) and separate as memory
accumulates. Growing the library to $2{,}325$ experiences costs MemAP $14$ points
($0.98 \rightarrow 0.84$), the dense retriever $29$ points ($0.80 \rightarrow
0.51$), and A-MEM $35$ points ($0.77 \rightarrow 0.42$); the curve for MemAP is
also the only one \rev{of these three} that flattens, remaining within $6$ points of its value at
$500$ experiences. The gap is therefore a property of scale rather than a constant
offset, which matters precisely in the regime that lifelong agent memory targets.
We attribute the difference to what each representation preserves. A dense
embedding of a trajectory places \textit{nearest} and \textit{farthest} at nearly
the same point, so once enough near-duplicates enter the store the gold is no
longer separable, whereas MemAP's symbolic decomposition keeps the procedural
shape in a distinct slot from the entities that fill it. This reading is supported
by an ablation on A-MEM: its LLM-written notes and its memory graph are, as
released, invisible to retrieval, since only the raw note text is embedded and
link-expanded neighbours are appended after the top-$k$ cut and discarded by it.
Repairing both defects raises A-MEM only to $0.43$ at full library, still below
the plain dense baseline, which indicates that the shortfall is one of
representation and not of engineering.

\rev{NesyProAct's Hit@5 is $0.227$, $0.232$, $0.223$, and $0.223$ at $59$,
$284$, $959$, and $2{,}325$ experiences, against $0.977$, $0.909$, $0.891$,
and $0.840$ for MemAP. NesyProAct stores skills that apply only when
their preconditions match the current state, so its retrieval holds for a
small share of the queries and does not change with the memory size. MemAP keeps each
experience as a separate record, failed ones included, and retrieves it
through similar symbolic interfaces, so the relevant experience stays
reachable as the memory grows.}

\subsection{Repeated-Error Probe}
\label{subsec:repeated-error}

We test whether experience in memory actually steers the agent away from actions
that have already failed. From the experience library MemAP accumulated on
WebArena GitLab, we collect every decision context that contains a
\emph{recorded failure}: a \texttt{click} or \texttt{hover} action that failed
in every record of that context. Keeping the contexts for which
the proposer returns at least one valid candidate gives $62$ decision
points ($42$ pages, $95$ recorded failures). At each point, the
agent faces the same decision context again and chooses from a candidate pool
consisting of the proposer's candidates together with the recorded failures.

To isolate how memory is \emph{used} from how it is \emph{retrieved}, every method
receives the same oracle memory: all records of that decision context. Thus,
differences between methods cannot be attributed to retrieval quality or memory
coverage. We compare \rev{four} methods on the same backbone (\texttt{gpt-4o}):
\emph{No memory}; \emph{A-MEM}, where the records are rendered as
natural language in the prompt and the LLM selects the action;
\rev{\emph{NesyProAct}, where a recorded failure is passed to an LLM repair
step that makes the final choice;} and
\emph{MemAP}, where the records are compiled into the value program
$\mathcal{F}_{V}$ and the constraint program
$\mathcal{F}_{C}$, which score and filter the candidates. The
\emph{repeated-error rate} (RER) is the fraction of selections that fall on a
recorded failure, computed over $5$ queries per point. We report it over all
points and over the \emph{prior-conflict} points, where the memory-free agent
selects the recorded failure in at least $3$ of $5$ queries. This subset serves
as a stress test for cases in which prior experience must override the model's
own action preference.

\begin{table}[t]
\centering
\small
\caption{\textbf{Repeated-error rate} on WebArena GitLab
(\texttt{gpt-4o}, oracle memory). Lower is better. Brackets give $95\%$
bootstrap confidence intervals over decision points.}
\label{tab:repeated-error}
\begin{tabular}{lcc}
\toprule
Method & All points ($n{=}62$) & Prior-conflict ($n{=}17$) \\
\midrule
No memory
& 0.268 {\scriptsize[0.165, 0.381]}
& 0.965 {\scriptsize[0.906, 1.000]} \\
A-MEM
& 0.106 {\scriptsize[0.042, 0.184]}
& 0.306 {\scriptsize[0.118, 0.506]} \\
\rev{NesyProAct}
& \rev{0.042 {\scriptsize[0.017, 0.067]}}
& \rev{0.153 {\scriptsize[0.059, 0.247]}} \\
\textbf{MemAP}
& \textbf{0.003} {\scriptsize[0.000, 0.010]}
& \textbf{0.012} {\scriptsize[0.000, 0.035]} \\
\bottomrule
\end{tabular}
\end{table}

Table~\ref{tab:repeated-error} shows that providing the same failure experience
does not guarantee that it affects subsequent decisions when memory is supplied
only as text. Across all decision points, A-MEM reduces RER from
$26.8\%$ to $10.6\%$, but does not eliminate repeated failures. We further
isolate prior-conflict points as a stress test in which the memory-free policy
exhibits a persistent preference for a previously failed action. Despite
receiving oracle memory that explicitly contains this failure, the
A-MEM agent still selects the failed action in $30.6\%$ of its
decisions. In contrast, MemAP reduces RER to only $0.3\%$ across all points and
$1.2\%$ on prior-conflict points.
\rev{NesyProAct lies in between, at $4.2\%$ and $15.3\%$. Like A-MEM, it
leaves the final choice to the LLM (through an LLM repair step rather than
prompt text), so repeats remain where the LLM itself prefers the failed
action. MemAP instead makes the decision deterministically: its programs
filter out inadmissible actions and rank the rest by estimated return, so
previously failed, low-scoring actions are not selected.}

Since the backbone, candidate pool, page state, and available memory records are
held fixed, this difference isolates how retrieved experience enters decision
making. With A-MEM, failure records remain advisory evidence whose
effect depends on the model's interpretation and can therefore be overridden by
its action preference. MemAP instead compiles the same records into deterministic
admissibility and value computations, making their contribution to candidate
evaluation explicit and reducing repeated failures by an order of magnitude
even when the model's prior preference conflicts with the recorded experience.

\subsection{Additional Experiment: Stability Across Repeated Runs}
\label{sec:stability}

To assess whether the performance gains of MemAP are robust to run-to-run stochasticity, we repeat the full WebArena evaluation three times using both GPT-4o and GPT-5 as the backbone model. Each run evaluates the same 812 tasks under identical experimental settings. Table~\ref{tab:stability} reports the mean success rate (SR) and standard deviation across the three runs for each domain and the overall benchmark.

\begin{table}[t]
\centering
\caption{\textbf{Stability across repeated runs on WebArena.} We report success rate (SR, \%) as mean $\pm$ standard deviation over three independent runs.}
\label{tab:stability}
\resizebox{\linewidth}{!}{
\begin{tabular}{lccccccc}
\toprule
\textbf{Method} &
\textbf{Shop} &
\textbf{Admin} &
\textbf{Reddit} &
\textbf{GitLab} &
\textbf{Map} &
\textbf{Cross} &
\textbf{Overall} \\
\midrule
MemAP (GPT-4o)
& $62.0 \pm 2.8$
& $59.2 \pm 0.8$
& $76.7 \pm 1.1$
& $57.6 \pm 0.3$
& $62.4 \pm 2.8$
& $51.4 \pm 1.2$
& $\mathbf{61.7 \pm 0.1}$ \\

MemAP (GPT-5)
& $68.8 \pm 3.3$
& $67.9 \pm 2.3$
& $81.8 \pm 1.1$
& $61.5 \pm 1.7$
& $72.5 \pm 2.8$
& $55.6 \pm 3.2$
& $\mathbf{68.4 \pm 0.8}$ \\
\bottomrule
\end{tabular}
}
\end{table}

Across individual domains, the standard deviation ranges from only $0.3$ to $3.3$ percentage points, indicating limited variation across repeated executions despite the stochasticity of LLM-based web agents. More importantly, the aggregate results are substantially more stable: the overall standard deviations are only $0.1$ and $0.8$ percentage points for GPT-4o and GPT-5, respectively. This is expected because the overall metric aggregates performance across all 812 tasks, reducing the effect of task- and domain-specific fluctuations.

The three-run mean results are also highly consistent with the single-run results reported in Table~\ref{tab:web-agent-comparison}. MemAP obtains an average overall SR of $61.7\%$ with GPT-4o and $68.4\%$ with GPT-5, compared with the corresponding single-run results of $61.9\%$ and $68.7\%$. The differences are therefore only $0.2$ and $0.3$ percentage points, respectively. Together, these results indicate that the reported performance of MemAP is reproducible across repeated executions and is not attributable to a single favorable run.

\input{sections/appendix_additional}

\section{A-MEM and MemAP: Where Memory Adaptation Enters Decision Making}
\label{subsec:amem-memap-comparison}

A-MEM already constructs structured notes, establishes links among them,
and revises the attributes of existing notes as new memories
arrive~\citep{xu2026amem}. Structure and evolution are therefore shared
properties of the two systems, not the mechanism that separates them.
The distinguishing mechanism lies in \textbf{what is matched, what evidence
drives revision, and where the revised memory enters action selection}.
A-MEM organizes textual notes around semantic relatedness for retrieval;
MemAP matches typed symbolic structure and uses records carrying observed
returns to compute admissibility and value.

This difference has a direct policy consequence. A-MEM's retrieved notes
condition the model's proposal. MemAP instead applies $\mathcal{F}_C$ to
construct $\mathcal{A}_C$ and uses $\mathcal{F}_V$ or $\mathcal{F}_N$ to
rank its members before the control rule in Eq.~\eqref{eq:decide} selects
an action. The program definitions remain fixed, while updates to
$(\mathcal{M},G,\tau_{\mathrm{sim}},\tau_R)$ change which precedents
activate, which actions remain admissible, and how those actions are
ranked. Scope and lifecycle operations remain internal to
$(\mathcal{M},G)$; they do not introduce additional decision modules.
\textbf{A-MEM adapts the organization of experience presented
for interpretation; MemAP adapts the return-grounded operator that
constrains and values the next decision.}

\begin{table}[!ht]
    \centering
    \caption{\textbf{Memory adaptation reaches different points in the
    decision process.} A-MEM changes the organization of experience
    presented to the model; MemAP changes the admissible action set and
    the values assigned within it.}
    \label{tab:amem-memap-comparison}
    \footnotesize
    \setlength{\tabcolsep}{3.2pt}
    \renewcommand{\arraystretch}{1.13}
    \begin{tabularx}{\linewidth}{@{}p{0.18\linewidth}XX@{}}
        \toprule
        \textbf{Mechanism} & \textbf{A-MEM} & \textbf{MemAP} \\
        \midrule

        Matching substrate
        & Textual-note embeddings seed retrieval; learned links expand
          the resulting neighborhood
        & Typed entities, relations, and predicates are compared through
          $G$ to estimate structural transferability \\

        Update evidence
        & A new note together with LLM-inferred relations to nearby notes
        & An observed return $r$ per state--query--action record and a
          trajectory return $R$ for reflection \\

        Evolved state
        & Contextual descriptions, tags, and links, changing memory
          organization and the linked context later exposed
        & $(\mathcal{M},G,\tau_{\mathrm{sim}},\tau_R)$, changing active
          precedents, constraints, action scores, and the
          exploitation--exploration boundary \\

        Decision interface
        & Retrieved notes and linked neighbors condition the LLM; their
          behavioral effect is mediated by in-context interpretation
        & $\mathcal{F}_C$ operates over $\mathcal{M}$ to gate
          admissibility, while $\mathcal{F}_V$ and $\mathcal{F}_N$
          operate over $\mathcal{M}^{*}(x)$ to score admissible actions \\
        \bottomrule
    \end{tabularx}
\end{table}

\newpage

\section{Primitive Action Space}
\label{sec:action}

To ground the agent's behavior within the simulated web environment, we adopt the standard primitive action space provided by the WebArena benchmark, which interfaces with the browser via the BrowserGym framework. The comprehensive set of these atomic operations is detailed in Table~\ref{tab:primitive_actions}. For structural clarity, this fundamental action space $\mathcal{A}$ is partitioned into four operational dimensions: core element manipulation, page-level navigation, browser tab control, and human-agent communication.

\begin{table}[ht]
\centering
\caption{Primitive action space $\mathcal{A}$ utilized across all evaluation scenarios.}
\label{tab:primitive_actions}
\footnotesize
\begin{tabular}{@{}ll@{}}
\toprule
\textbf{Action} & \textbf{Functionality} \\
\midrule
\multicolumn{2}{@{}l}{\textbf{Basic Interactions}} \\
\texttt{noop(wait\_ms)} & Idle for specified duration. \\
\texttt{click(elem)} & Activate an element. \\
\texttt{hover(elem)} & Move cursor over an element. \\
\texttt{fill(elem, value)} & Input text into an element. \\
\texttt{keyboard\_press(key\_comb)} & Execute a key combination. \\
\texttt{scroll(x, y)} & Scroll in horizontal or vertical direction. \\
\texttt{select\_option(elem, options)} & Choose from available options. \\
\midrule
\multicolumn{2}{@{}l}{\textbf{Page Navigation}} \\
\texttt{goto(url)} & Navigate to specified URL. \\
\texttt{go\_back()} & Return to previous page. \\
\texttt{go\_forward()} & Advance to next page. \\
\midrule
\multicolumn{2}{@{}l}{\textbf{Tab Management}} \\
\texttt{new\_tab()} & Create a new browser tab. \\
\texttt{tab\_close()} & Close active tab. \\
\texttt{tab\_focus(index)} & Switch to specified tab. \\
\midrule
\multicolumn{2}{@{}l}{\textbf{User Communication}} \\
\texttt{send\_msg\_to\_user(text)} & Deliver message to user. \\
\texttt{report\_infeasible(reason)} & Indicate task cannot be completed. \\
\bottomrule
\end{tabular}
\end{table}

\section{Symbolic Query Representation}

To bridge the semantic gap between open-ended natural language and deterministic execution, MemAP translates raw user instructions into a formal symbolic representation. As demonstrated in the snapshot below, this parsing step factorizes the query into explicit entities ($e_i$), semantic types ($\zeta^e$), and symbolic relations ($\zeta^r$). This structured decoupling forms the initial predicate space $\mathcal{P}$ required for precise graph-matching and verification.

\newpage

\begin{lstlisting}[frame=single, basicstyle=\ttfamily\small, breaklines=true, xleftmargin=2pt, xrightmargin=2pt]

Raw User Query 1 in Admin: 
"What is the top-1 best-selling brand in Quarter 1 2022"

======================================================================

  "symbolic_query": {
    "query_type": "lookup",
    "entities": [
      {
        "entity_id": "E1",
        "entity_type": "product",
        "surface_form": "brand",
        "constraints": [
          {
            "constraint_id": "C1",
            "attribute": "time",
            "operator": "=",
            "value": "Quarter 1 2022"
          }]}
    ],
    "result_structure": {
      "output_mode": "with_output",
      "result_items": [
        {
          "result_id": "R1",
          "result_type": "entity",
          "result_description": "top-1 best-selling brand",
          "linked_entities": [
            "E1"
          ]
        }
      ],
      "output_relation": "single(R1)"
    }
  }
  
\end{lstlisting}

\newpage
\begin{lstlisting}[frame=single, basicstyle=\ttfamily\small, breaklines=true, xleftmargin=2pt, xrightmargin=2pt]

Raw User Query 2 in Map: 
"I will arrive Pittsburgh Airport soon. Provide the name of a Hyatt hotel in the vicinity, if available. Then, tell me the the minimal driving time to a supermarket from the hotel."

======================================================================

  "symbolic_query": {
    "query_type": "retrieve",
    "entities": [
      {
        "entity_id": "E1",
        "entity_type": "place",
        "surface_form": "Pittsburgh Airport",
        "constraints": []
      },
      {
        "entity_id": "E2",
        "entity_type": "place",
        "surface_form": "Hyatt hotel",
        "constraints": [
          {
            "constraint_id": "C1",
            "attribute": "location",
            "operator": "=",
            "value": "vicinity of Pittsburgh Airport"
          }]},
      {
        "entity_id": "E3",
        "entity_type": "organization",
        "surface_form": "supermarket",
        "constraints": []
      }
    ],
    "result_structure": {
      "output_mode": "with_output",
      "result_items": [
        {
          "result_id": "R1",
          "result_type": "entity",
          "result_description": "name of a Hyatt hotel in the vicinity of Pittsburgh Airport",
          "linked_entities": [
            "E1",
            "E2"
          ]},
        {
          "result_id": "R2",
          "result_type": "time",
          "result_description": "minimal driving time from the Hyatt hotel to a supermarket",
          "linked_entities": [
            "E2",
            "E3"]}],
      "output_relation": "parallel(R1,R2)"
    }
\end{lstlisting}

\newpage
\section{Prompt}

\begin{tcolorbox}[
    enforce breakable,        %
    enhanced,
    colback=gray!5!white,
    colframe=red!40!black,
    fonttitle=\bfseries\sffamily,
    coltitle=white,
    title={Prompt for Parser},
    attach boxed title to top left={yshift=-2mm, xshift=2mm},
    boxed title style={colback=red!40!black, sharp corners, rounded corners=northeast},
    sharp corners,
    rounded corners=south,
    boxrule=0.8pt,
    top=4mm,
    pad at break=0pt,         %
]
\begin{lstlisting}[
    basicstyle=\small\ttfamily,
    breaklines=true,
    keepspaces=true,
    columns=fullflexible,
    frame=none
]
You are a query parser. Convert the user query into the fixed JSON schema.
Input: a natural language query. Output: one JSON object ONLY.

JSON schema:
{ "query_type": "",
  "entities": [{
      "entity_id": "","entity_type": "","surface_form": "",
      "constraints": [
        {"constraint_id": "","attribute": "","operator": "","value": ""}]}],
  "result_structure": {
    "output_mode": "",
    "result_items": [
      {
        "result_id": "","result_type": "","result_description": "","linked_entities": []}],
    "output_relation": ""}
}
    Field Rules:
1. query_type: overall task type of the query
    1.a retrieve: find or select an object. Example: "Tell me the   closest restaurant to campus."
    1.b lookup: check or read information about an object or relation. Example: "What is the price range of wireless earphone in the One Stop Market?"
    1.c compare: compare two or more candidates. Example: "Which is faster, walking or driving from CMU to the library?"
    1.d act: perform an action. Example: "Open my latest created issue with theme editor in the title."
2. entities: list of entities mentioned in the query.
    2.a entity_type: type of the entity, determined by its semantic meaning in the query.
        Available types: <<ENTITY_TYPES_DESC>>. 
    If none of the above fits, create a new type: use a single lowercase word with strong generalizability (e.g. "route", "review", "rule"). Avoid "other"
    unless truly no meaningful type can be assigned.
    2.b surface_form: the exact text span in the query that corresponds to the entity.
    * Example: query: "Tell me the closest restaurant(s) to university center at Carnegie Mellon University" surface_form examples: "restaurant(s)", "university center", "Carnegie Mellon University"
    * Copy the span from the query as directly as possible. Do not normalize or rewrite it unless needed by the schema.
    2.c constraints: list of constraints on the entity, if any. If no constraint is needed, use an empty list.
    - attribute: the aspect used to further restrict an entity.
    Example: price: price-related restriction. "< 200 dollars"
    - operator: relation between attribute and value. = : exact match. Example: status = closed. != : not equal. Example: status != closed. contains: text contains keyword. Example: title contains "theme editor". <= : less than or equal. Example: price <= 100. >= : greater than or equal. Example: count >= 5. < : less than. Example: time < 1 hour. > : greater than. Example: distance > 5 miles
        
\end{lstlisting}
\end{tcolorbox}

\begin{tcolorbox}[
    enforce breakable,        %
    enhanced,
    colback=gray!5!white,
    colframe=red!40!black,
    fonttitle=\bfseries\sffamily,
    coltitle=white,
    title={Prompt for Parser (Cont.)},
    attach boxed title to top left={yshift=-2mm, xshift=2mm},
    boxed title style={colback=red!40!black, sharp corners, rounded corners=northeast},
    sharp corners,
    rounded corners=south,
    boxrule=0.8pt,
    top=4mm,
    pad at break=0pt,         %
]
\begin{lstlisting}[
    basicstyle=\small\ttfamily,
    breaklines=true,
    keepspaces=true,
    columns=fullflexible,
    frame=none
]
    - value: the value used by the constraint.
    * Examples of full constraints: {"constraint_id": "C1", "attribute": "location", "operator": "=", "value": "Pittsburgh"}
3. result_structure: expected structure of the query result.
    3.a output_mode: whether the task expects an explicit returned result. - with_output: the task returns one or more results. Example: asking for price, distance, count, or entity. - without_output: the task mainly performs an action. Example: clicking like, opening an issue, submitting a form
    3.b result_type: semantic type of a result item.
        Available types: <<RESULT_TYPES_DESC>>
    If none of the above fits, create a new type: use single lowercase word with strong generalizability (e.g. "rating", "rank", "percentage"). Avoid "custom/other" unless truly no meaningful type can be assigned.
    3.c result_description: short semantic description of the result item. Example: "walking duration from Carnegie Mellon University to apple store shadyside"
    3.d linked_entities: entities directly involved in this result item. Example: if the result is distance from CMU to Starbucks, linked_entities can be ["E1", "E2"]
4. output_relation: relation among final result items.
    - single(R1): one final result. Example: "What is the price?" - parallel(R1,R2): multiple final results returned side by side. Example: "count and total spend"
    - compute(R1,R2): final output is computed from multiple results. Example: total duration = walk time + drive time
    - compare(R1,R2): final output compares multiple results. Example: compare walking time and driving time
    - list(R1,R2,R3): final output is a list of results. Example: top 3 items
    - null: no explicit returned output
    The relation can be recursive. For example, compare(R1, compute(R2,R3)) means R1 is compared with the computed result of R2 and R3.
Input:<<<USER_QUERY>>>
Output:
        
\end{lstlisting}
\end{tcolorbox}

\section{Case Study}
\label{appendix:case_study}
We present a detailed case study on the task \textit{``What is the top-1 best-selling brand in Quarter 1 2022?''} executed on the 
   shopping administration site. At the decision step analyzed in this case study, the agent has already navigated to the Bestsellers report configuration page     
  (\texttt{/admin/reports/sales/bestsellers/}). A representative excerpt of the key interactive elements is shown below:                                              
  \begin{tcolorbox}[
    breakable,
    enhanced,
    arc=4pt,                          %
    outer arc=4pt,
    colback=teal!2!white,             %
    colframe=teal!40!black,           %
    boxrule=0.8pt,                    %
    left=5pt, right=5pt, top=5pt, bottom=5pt, %
    fontupper=\small\ttfamily,
    before upper=\csname @nobreakfalse\endcsname
]
\begin{lstlisting}[
    basicstyle=\small\ttfamily,
    breaklines=true,
    keepspaces=true,
    columns=fullflexible,
    frame=none                        % <--- 禁用原生的死板边框
]
  [700] menubar ''                                    
    [156] link '\ue60b SALES'                         
    [339] link '\ue60a REPORTS'
    [226] link '\ue609 MARKETING'                     
  [714] button 'Show Report'
  [741] combobox 'Period' % [options: Day, Month, Year]     
  [750] combobox 'From' % (date range start)
  [760] combobox 'To'   % (date range end)              
  [771] button '\ue635 Export'
  [793] link   'Order Qty' % (sortable column header) 
\end{lstlisting}
\end{tcolorbox}       
  \noindent The agent must select \texttt{Year} from the \texttt{Period} combobox~[741], set the date range to cover Q1 2022, and click 
  \texttt{Show Report}~[714] to surface the ranked sales data. This single decision step is non-trivial: the action space contains multiple
   plausible targets (\textit{e.g.}, clicking \texttt{Show Report} directly, selecting a period, clicking a column header to sort), each   
  with different expected outcomes. The following subsections decompose this step along three dimensions captured by our framework.

  \subsection{Structural Retrieval}
\label{sec:case_structural_retrieval}

\begin{figure}[t]
    \centering
    \begin{tikzpicture}[
        x=0.95cm,
        y=0.56cm,
        font=\footnotesize
    ]
        \node at (2.5,1.1)
            {\texttt{order}: time constraints};

        \foreach \op/\col in {=/1,\le/2,\ge/3,\min/4,\max/5}
            \node at ({\col-0.5},0.45) {$\op$};

        \node[anchor=east] at (-0.15,0.45)
            {\texttt{product}};
        \node[anchor=east] at (-0.15,-0.5)
            {\texttt{time:}$=$};
        \node[anchor=east] at (-0.15,-1.5)
            {\texttt{time:}$\le$};
        \node[anchor=east] at (-0.15,-2.5)
            {\texttt{time:}$\ge$};

        \GHeatCell{1}{1}{0.750}
        \GHeatCell{2}{1}{1.000}
        \GHeatCell{3}{1}{1.000}
        \GHeatCell{4}{1}{0.371}
        \GHeatCell{5}{1}{0.067}

        \GHeatCell{1}{2}{1.000}
        \GHeatCell{2}{2}{0.980}
        \GHeatCell{3}{2}{0.375}
        \GHeatCell{4}{2}{0.495}
        \GHeatCell{5}{2}{0.211}

        \GHeatCell{1}{3}{0.980}
        \GHeatCell{2}{3}{0.975}
        \GHeatCell{3}{3}{0.660}
        \GHeatCell{4}{3}{0.500}
        \GHeatCell{5}{3}{0.158}

        \draw[black!20, line width=0.4pt]
            (0,0) rectangle (5,-3);

        \node[anchor=west, font=\scriptsize] at (0,-3.5)
            {Low ($<0.5$)};
        \node[anchor=east, font=\scriptsize] at (5,-3.5)
            {High ($>0.5$)};

        \shade[
            left color=GHeatLow,
            middle color=white,
            right color=GHeatHigh
        ] (0,-4.05) rectangle (5,-3.8);

        \foreach \val/\pos in {0/0,0.5/2.5,1/5}{
            \draw[black!45]
                (\pos,-4.05) -- (\pos,-4.15);
            \node[below, font=\scriptsize]
                at (\pos,-4.15) {$\val$};
        }
    \end{tikzpicture}
    \caption{Learned transferability between time constraints
    on \texttt{product} (rows) and \texttt{order} (columns),
    queried from $G$. Only learned entries are shown.}
    \label{fig:graph_query_heatmap}
\end{figure}
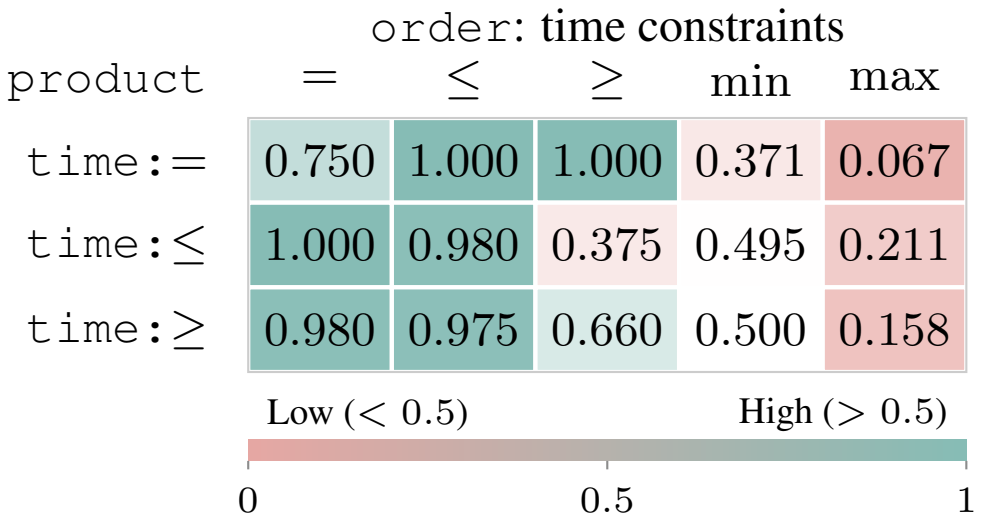

The current query concerns an entity of type \texttt{product},
with a predicate on \texttt{time} using the equality operator $=$.
Structural retrieval consults the relation graph $G$ for
correspondences learned from previous tasks.
Figure~\ref{fig:graph_query_heatmap} illustrates the resulting
transferability scores for experience involving entities of type
\texttt{order} under different temporal constraints.
The current query corresponds to the \texttt{time:}$=$ row:
the learned scores are $0.750$ for equality and $1.000$ for both
$\le$ and $\ge$.
These scores encode prior evidence of transferability across
entity types and predicates, supporting retrieval beyond exact
type matches.

    \subsection{Proposals and Scoring}

\begin{wraptable}{r}{0.5\textwidth}
    \vspace{-15pt}
    \centering
    \small
    \renewcommand{\arraystretch}{1.2}
    \caption{Action proposals and Reward scores.}
    \label{tab:action_proposals}
    \begin{tabular}{c l c}
        \toprule
        \textbf{\#} & \textbf{Action Proposal} & $\mathcal{F}_{V}$ \\
        \midrule
        1 & {\scriptsize\texttt{select\_option('741', 'Year')}} & 0.571 \\
        2 & {\scriptsize\texttt{click('793')}} & 0.485 \\
        3 & {\scriptsize\texttt{click('771')}} & 0.385 \\
        4 & {\scriptsize\texttt{click('714')}} & 0.381 \\
        5 & {\scriptsize\texttt{click('750')}} & 0.379 \\
        \bottomrule
    \end{tabular}
    \vspace{-10pt}
\end{wraptable}

As illustrated in Table~\ref{tab:action_proposals}, the system evaluates five candidate actions derived from the current environmental observation. These proposals include: 
(i)~selecting `Year' in the `Period' combobox (ID: 741) to set temporal granularity; 
(ii)~clicking the `Order Qty' link (ID: 793) for sorting; 
(iii)~triggering the `Export' button (ID: 771); 
(iv)~refreshing the view via `Show Report' (ID: 714); and 
(v)~interacting with the `From' date picker (ID: 750). 

Proposal 1 achieves the highest score 0.571 which is larger than current $\tau_{R,k}$, demonstrating that the scoring mechanism correctly identifies parameter configuration as a mandatory prerequisite to terminal actions like exporting or refreshing the report.

\newpage
\subsection{Symbolic State and Action}
The following presents the symbolic state and action representations corresponding to the \texttt{select\_option('741', 'Year')} operation.
\begin{lstlisting}[frame=single, basicstyle=\ttfamily\small, breaklines=true, xleftmargin=2pt, xrightmargin=2pt]
Symbolic action: 
action = {
    "action_type": "select_option",
    "target_uid": "741",
    "element_name": "Period",
    "action_parameter": "Year",
    "predicate_verifier": ["value='Year'"]
} 

Symbolic state:
state = {
    "target_element": {
        "node_id": 741,"role": "combobox","name": "Period","value": "Year",
    },
    "local_structure": {
        "parent": {"type": "group", "name": "Filter", "node_id": 731},
        "children": [
            {"type": "option", "name": "Day", "node_id": 742},
            {"type": "option", "name": "Month", "node_id": 743},
            {"type": "option", "name": "Year", "node_id": 744}
        ],
        "neighbors": [
            {"type": "LabelText", "name": "Period", "node_id": 738},
            {"type": "textbox", "name": "From *", "node_id": 750},
        ]}}

\end{lstlisting}

\newpage
\section{Cross-Site Generalization Tasks}

\subsection{Amazon Tasks}

\begin{tcolorbox}[      %
    enhanced,
    colback=gray!5,
    colframe=black!60,
    fonttitle=\bfseries\sffamily,
    coltitle=white,
    title={Amazon Cross-Site Generalization Tasks (39 no-login)},
    attach boxed title to top left={yshift=-2mm, xshift=2mm},
    boxed title style={colback=red!40!black, sharp corners, rounded corners=northeast},
    sharp corners,
    rounded corners=south,
    boxrule=0.8pt,
    top=4mm,
    pad at break=0pt,         %
]
\textbf{Search \& Filter (20)}
\begin{enumerate}[leftmargin=*,itemsep=2pt]
  \item[\textbf{001}] Search for an "ergonomic office chair" from the brand 'Herman Miller' that costs between \$500 and \$1000.
  \item[\textbf{002}] Find "27-inch 4k 144hz gaming monitors" that are eligible for Prime shipping.
  \item[\textbf{003}] Look for an "air fryer toaster oven combo" with at least a 20-quart capacity and a customer rating of 4 stars or higher.
  \item[\textbf{004}] Search for new "Sony WH-1000XM5 headphones" in the color 'Silver'.
  \item[\textbf{005}] Find "silicone pet grooming gloves" designed specifically for cats with long hair.
  \item[\textbf{006}] Search for 'Apple' "laptops" with at least 16GB of RAM and sort them by price from high to low.
  \item[\textbf{007}] Find "robotic vacuums" from the brand 'iRobot' with a self-emptying feature, and sort the results by average customer review.
  \item[\textbf{008}] Search for 'Vitamix' "blenders" with at least 1200 watts of power and sort them by price from low to high.
  \item[\textbf{009}] Look for "science fiction books" by author 'Andy Weir' in paperback format and sort them by publication date, with newest first.
  \item[\textbf{010}] Search for waterproof "men's winter jackets" in size 'Large' and sort by newest arrivals.
  \item[\textbf{011}] Find "android tablets" with at least 64GB of storage that cost less than \$200.
  \item[\textbf{012}] Show me "men's running shoes" from the brand 'Brooks' in size 10.5.
  \item[\textbf{013}] Find programmable "coffee makers" under \$75 that have a 4-star rating or higher.
  \item[\textbf{014}] Look for "QLED 4K televisions" from the brand 'Samsung' with a screen size of '65 inches'.
  \item[\textbf{015}] Find waterproof "women's hiking boots" from the brand 'Merrell' in size 8 that are eligible for Prime shipping.
  \item[\textbf{016}] Search for "Whey Isolate protein powder", filter by the flavor 'Unflavored', and a customer rating of 4 stars and up.
  \item[\textbf{017}] Find "board games" suitable for "2 players" and for ages "12 and up" with an average customer review of at least 4 stars.
  \item[\textbf{018}] Look for color-changing "smart home light bulbs" that are compatible with "Amazon Alexa".
  \item[\textbf{019}] Find the cheapest "1TB NVMe SSD" with a minimum read speed of 5,000MB/s.
  \item[\textbf{020}] From the brand 'Ninja', show me the least expensive "air fryer" with a minimum capacity of 6 quarts
\end{enumerate}

    \textbf{Product Info (10)}
\begin{enumerate}[leftmargin=*,itemsep=2pt]
    \item[\textbf{021}] Find the current price and the screen size in inches of the "Kindle Paperwhite (16 GB)".
  \item[\textbf{022}] Go to the product page for the "Instant Pot Duo 7-in-1" and find both its capacity in quarts and its item weight.
  \item[\textbf{023}] On the product page for the "Anker PowerCore 10000" power bank, find reviewers who mention the word "travel" and list their names along with the star rating they gave.
  \item[\textbf{024}] For the "Sony WH-1000XM5" headphones, summarize the main criticisms mentioned in the 1-star and 2-star reviews.
\end{enumerate}

\end{tcolorbox}

\begin{tcolorbox}[      %
    enhanced,
    colback=gray!5,
    colframe=black!60,
    fonttitle=\bfseries\sffamily,
    coltitle=white,
    title={Amazon Cross-Site Generalization Tasks (39 no-login, Cont.)},
    attach boxed title to top left={yshift=-2mm, xshift=2mm},
    boxed title style={colback=red!40!black, sharp corners, rounded corners=northeast},
    sharp corners,
    rounded corners=south,
    boxrule=0.8pt,
    top=4mm,
    pad at break=0pt,         %
]

\begin{enumerate}[leftmargin=*,itemsep=2pt]
  \item[\textbf{025}] For the "Breville Barista Express Espresso Machine", find positive customer reviews (4 stars or higher) that specifically talk about the "steam wand".
  \item[\textbf{026}] Summarize the positive comments from 5-star reviews for the "Kindle Scribe" that specifically mention the "writing experience".
  \item[\textbf{027}] Summarize what customers in 3-star reviews say about the battery life of the "Apple AirPods Pro (2nd Generation)".
  \item[\textbf{028}] Find the product page for the book "Dune" by Frank Herbert, list the available formats, and find the price of the Mass Market Paperback edition.
  \item[\textbf{029}] Check the product page for the "Logitech MX Master 3S" mouse to see if it is compatible with both macOS and Windows 11.
  \item[\textbf{030}] Find the "LEGO Star Wars Millennium Falcon" set (model 75257) and list its item dimensions and the manufacturer's recommended age range.
\end{enumerate}

\textbf{Site Navigation (9)}
\begin{enumerate}[leftmargin=*,itemsep=2pt]
  \item[\textbf{031}] Navigate to the "Today's Deals" section and then filter to see only deals in the "Electronics" category.
  \item[\textbf{032}] Go to the "Best Sellers in Books" page and then navigate to the "Science Fiction \& Fantasy" sub-category.
  \item[\textbf{033}] Show me the new releases in the "Electronics" category from the "Last 30 days".
  \item[\textbf{034}] Go to the Amazon "Gift Cards" page and then find the "eGift Cards" section.
  \item[\textbf{035}] Navigate to the customer service section and find help related to "A delivery, order or return".
  \item[\textbf{036}] Find Amazon's return policy page and determine the return window for a new television.
  \item[\textbf{037}] Find the help page on tracking packages and identify what to do if the tracking information is not updating.
  \item[\textbf{038}] Navigate to the "Coupons" section of the website and filter to see coupons for "Grocery \& Gourmet" products.
  \item[\textbf{039}] Find "Amazon Basics" products in the "Home \& Kitchen" category and sort the results by newest arrivals.
\end{enumerate}
\end{tcolorbox}

\subsection{Target Tasks}

\begin{tcolorbox}[
    enhanced,
    colback=cyan!3,
    colframe=cyan!35!black,
    fonttitle=\bfseries\sffamily,
    coltitle=white,
    title={Target Cross-Site Generalization Tasks (36 no-login)},
    attach boxed title to top left={yshift=-2mm, xshift=2mm},
    boxed title style={
        colback=cyan!35!black,
        sharp corners,
        rounded corners=northeast
    },
    sharp corners,
    rounded corners=south,
    boxrule=0.8pt,
    top=4mm,
    pad at break=0pt
]

\textbf{Search \& Filter (20)}
\begin{enumerate}[leftmargin=*,itemsep=2pt]
  \item[\textbf{001}] Search for an "ergonomic office chair" from the brand 'Threshold' that costs between \$100 and \$250.
  \item[\textbf{002}] Find "27-inch 4K computer monitors" that are available for same-day delivery.
  \item[\textbf{003}] Look for an "air fryer toaster oven combo" with at least a 20-quart capacity and a guest rating of 4 stars or higher.
  \item[\textbf{004}] Search for new "Beats Studio Pro headphones" in the color 'Navy'.
  \item[\textbf{005}] Find "kitchen towels" from the brand 'Hearth \& Hand with Magnolia' that are 100\% cotton.
  \item[\textbf{006}] Search for "laptops" with at least 16GB of RAM from the brand 'HP' and sort them by price from high to low.
  \item[\textbf{007}] Find "robotic vacuums" from the brand 'iRobot' with a self-emptying feature, and sort the results by "Best sellers".
  \item[\textbf{008}] Search for "single-serve coffee makers" from the brand 'Keurig' and sort them by price from low to high.
  \item[\textbf{009}] Look for "LEGO Creator 3-in-1" sets and sort them by "Newest".
  \item[\textbf{010}] Search for "men's winter jackets" that are waterproof and in size 'Large', then sort by guest rating.
  \item[\textbf{011}] Find "patio conversation sets" that include a fire pit and cost less than \$750.
  \item[\textbf{012}] Show me "women's athletic shorts" from the brand 'All in Motion' in a size 'Medium'.
  \item[\textbf{013}] Find "electric toothbrushes" from the brand 'Philips Sonicare' with a guest rating of 4 stars or higher.
  \item[\textbf{014}] Look for "OLED 4K smart TVs" from the brand 'Sony' with a screen size of '65 inches', and filter for "Order Pickup".
  \item[\textbf{015}] Find "men's hiking boots" from the brand 'Merrell' in size 10 that are available for "Same Day Delivery".
  \item[\textbf{016}] Search for "blenders", filter for the 'Ninja' brand, models with Auto-iQ, and a guest rating of 5 stars.
  \item[\textbf{017}] Find "nursery gliders" from the brand 'DaVinci' that are currently on sale and available in the color 'Gray'.
  \item[\textbf{018}] Look for "Nintendo Switch" games that are rated "Everyone 10+" and have the "Action" genre selected.
  \item[\textbf{019}] Find the cheapest "8-cube organizer shelf" from the brand 'Brightroom' available in 'White'.
  \item[\textbf{020}] Show me the least expensive "carry-on luggage" that has a hardside exterior, spinner wheels, and is from the brand 'Made By Design'.
\end{enumerate}

 \textbf{Product Info (9)}
\begin{enumerate}[leftmargin=*,itemsep=2pt]
  \item[\textbf{021}] Find the current price and overall dimensions of the "Threshold designed with Studio McGee Herriman Wooden Console Table".
  \item[\textbf{022}] Go to the product page for the "Keurig K-Mini Single-Serve Coffee Maker" and find out if it has an auto shut-off feature and its water tank capacity from the item details.
  \item[\textbf{023}] On the product page for "Good \& Gather Organic Blue Corn Tortilla Chips", check the nutrition details to see the amount of sodium and dietary fiber per serving.
\end{enumerate}

\end{tcolorbox}

\begin{tcolorbox}[
    enhanced,
    colback=cyan!3,
    colframe=cyan!35!black,
    fonttitle=\bfseries\sffamily,
    coltitle=white,
    title={Target Cross-Site Generalization Tasks (36 no-login, Cont.)},
    attach boxed title to top left={yshift=-2mm, xshift=2mm},
    boxed title style={
        colback=cyan!35!black,
        sharp corners,
        rounded corners=northeast
    },
    sharp corners,
    rounded corners=south,
    boxrule=0.8pt,
    top=4mm,
    pad at break=0pt
]

\begin{enumerate}[leftmargin=*,itemsep=2pt]
  \item[\textbf{024}] For the "Beats Studio Pro" headphones, go to the Q\&A section and find out the reported battery life and if they come with a carrying case.
  \item[\textbf{025}] Find customer reviews for the "Dyson V8 Origin Cordless Stick Vacuum" that mention its performance on both "pet hair" and "hardwood floors".
  \item[\textbf{026}] What do customers in the 1- and 2-star reviews say about the fit and fabric quality of the "A New Day Women's High-Rise Slim Fit Ankle Jeans"?
   \item[\textbf{027}] Find the product page for the book "Fourth Wing" by Rebecca Yarros. What is the listed genre and the total number of pages in the item details?
  \item[\textbf{028}] Check the product page for the "Apple iPad 10.9-inch (10th Generation)" to see how many colors it is available in and if it is compatible with the 1st generation Apple Pencil.
  \item[\textbf{029}] Find the "Fisher-Price Laugh \& Learn Smart Stages Piggy Bank" toy and identify the manufacturer's suggested age range and the number of batteries required from the product details.
\end{enumerate}

    \textbf{Site Navigation (7)}
\begin{enumerate}[leftmargin=*,itemsep=2pt]
  \item[\textbf{030}] Navigate to the "Weekly Ad" section and find a deal on "Good \& Gather" brand ground beef.
  \item[\textbf{031}] Go to the "Clearance" section of the website and filter for "Home Deals" that are discounted by 50\% or more.
  \item[\textbf{032}] Go to the "Gift Cards" page and find the section for "Thank You" themed e-gift cards.
  \item[\textbf{033}] Find the store locator page and check the guest service hours and Starbucks hours for the Target store in Somerville, MA.
  \item[\textbf{034}] Find information on Target's return policy for electronics that have been opened and used.
  \item[\textbf{035}] From the homepage, navigate to the "Toys" category and filter for "Action Figures \& Playsets" from the brand "Marvel".
  \item[\textbf{036}] Find the "Top Deals" in the "Home" category and sort them by "Discount: High-low".
 .
\end{enumerate}
    
\end{tcolorbox}

%% file: sections/appendix_additional.tex
\subsection{\texorpdfstring{\rev{Comparison with Neuro-Symbolic Frameworks under GPT-5}}{Comparison with Neuro-Symbolic Frameworks under GPT-5}}
\label{subsec:nesy-gpt5}

\begin{revblock}
We compare MemAP with two neuro-symbolic frameworks,
NesyProAct~\citep{xiang2026nesyproact} and NSI~\citep{shao2026nsi}, under the
same GPT-5 backbone on WebArena-Lite (Table~\ref{tab:nesy-gpt5}). NesyProAct
and NSI keep what they learn in a skill library, whereas MemAP keeps every
step as a record and uses these records to filter and score each candidate
action.

\begin{revtab}
\captionof{table}{\textbf{Neuro-symbolic frameworks under GPT-5 on
WebArena-Lite.} Success rate (\%).}
\label{tab:nesy-gpt5}
\small
\setlength{\tabcolsep}{6pt}
\begin{tabular}{lccccccc}
\toprule
\textbf{Method (GPT-5)} & \textbf{GitLab} & \textbf{Map} & \textbf{Reddit}
& \textbf{Shopping} & \textbf{Admin} & \textbf{Wiki} & \textbf{Overall} \\
\midrule
NesyProAct & 47.8 & 41.7 & \textbf{52.5} & 54.5 & 48.6 & 33.3 & 49.1 \\
NSI        & \textbf{63.3} & 50.0 & 42.1 & 53.3 & 37.1 & 33.3 & 49.7 \\
\textbf{MemAP} & 53.1 & \textbf{64.3} & 42.9 & \textbf{76.1} & \textbf{62.9}
& \textbf{66.7} & \textbf{62.4} \\
\bottomrule
\end{tabular}
\end{revtab}

MemAP outperforms both frameworks in overall success rate, by $13.3$pp over
NesyProAct and $12.7$pp over NSI. The gap mainly stems from how MemAP uses
its experience. Failed and successful attempts are both recorded and both
used at decision time: recorded failures exclude actions, and recorded
returns rank the remaining ones (Appendix~\ref{subsec:gating-factorial}
reports their separate contributions). The repeated-error probe is
consistent with this account: given the same failure records, NesyProAct
repeats a recorded failure in $4.2\%$ of selections and MemAP in $0.3\%$
(Table~\ref{tab:repeated-error}). NSI also evolves its skill library, with
skill graphs honed after failures. MemAP's memory evolves online and at a
finer grain: after each trajectory, reflection revises the individual
records, their transfer relations, and the reuse thresholds.
\end{revblock}

\subsection{\texorpdfstring{\rev{End-to-End Cost and Latency}}{End-to-End Cost and Latency}}
\label{subsec:cost}

\begin{revblock}
We instrument every LLM call of every method on the same WebArena-Lite tasks
using GPT-4o and the same step budget. The benchmark evaluator is excluded
consistently across methods. The $k{=}5$ candidate actions are generated in a
single proposer call, not by repeated sampling.

\begin{revtab}
\captionof{table}{\textbf{Average end-to-end inference cost, latency, and
success rate} per task on WebArena-Lite (GPT-4o).}
\label{tab:cost-e2e}
\small
\setlength{\tabcolsep}{4pt}
\begin{tabular}{lcccccc}
\toprule
\textbf{Method}
& \shortstack{\textbf{LLM calls}\\\textbf{/ task} $\downarrow$}
& \shortstack{\textbf{Input tokens}\\\textbf{/ task} $\downarrow$}
& \shortstack{\textbf{Output tokens}\\\textbf{/ task} $\downarrow$}
& \shortstack{\textbf{SR}\\\textbf{(\%)} $\uparrow$}
& \shortstack{\textbf{Latency}\\\textbf{/ task (s)} $\downarrow$}
& \shortstack{\textbf{Tokens per}\\\textbf{solved task} $\downarrow$} \\
\midrule
ReAct      & \textbf{7.7}  & \textbf{53.7k}  & \textbf{584}   & 11.5 & 31.17 & 472.0k \\
ASI        & 8.9  & 92.8k  & 841   & 15.8 & \textbf{29.52} & 592.7k \\
A-MEM      & 9.4  & 65.3k  & 920   & 30.3 & 30.80 & 218.5k \\
NesyProAct & 20.3 & 104.2k & 2{,}926 & 44.2 & 61.19 & 242.4k \\
\textbf{MemAP} & 12.2 & 70.9k & 1{,}541 & \textbf{57.9} & 33.44 & \textbf{125.1k} \\
\bottomrule
\end{tabular}
\end{revtab}

MemAP uses $2.8$ parsing calls ($5.17$k tokens) and $2.5$ reflection calls
($16.94$k tokens) per task, totaling $5.3$ mechanism calls and $22.1$k tokens.
Candidate-action generation accounts for the remaining $6.9$ policy calls,
giving $12.2$ total LLM calls per task. MemAP has the lowest token cost per
solved task among all compared methods: its $125.1$k tokens per solved task
represent reductions of $73.5\%$ over ReAct, $78.9\%$ over ASI, $42.7\%$ over
A-MEM, and $48.4\%$ over NesyProAct. Compared with NesyProAct, MemAP reduces
total LLM calls by $39.9\%$ ($20.3 \rightarrow 12.2$) and total tokens per
task by $32.4\%$ ($107.1$k $\rightarrow 72.4$k), while achieving $57.9\%$
success against $44.2\%$.

Table~\ref{tab:cost-mech} separates token consumption into the policy
$\pi_\theta$ and the mechanism (parsing and reflection for MemAP).

\begin{revtab}
\captionof{table}{\textbf{Policy and mechanism cost} on WebArena-Lite
(GPT-4o).}
\label{tab:cost-mech}
\small
\setlength{\tabcolsep}{4pt}
\begin{tabular}{lccccc}
\toprule
\textbf{Method}
& \shortstack{\textbf{Mechanism LLM}\\\textbf{calls / task} $\downarrow$}
& \shortstack{\textbf{Policy $\pi_\theta$}\\\textbf{tokens / task} $\downarrow$}
& \shortstack{\textbf{Mechanism}\\\textbf{tokens / task} $\downarrow$}
& \shortstack{\textbf{Total LLM}\\\textbf{calls / step} $\downarrow$}
& \shortstack{\textbf{Total tokens}\\\textbf{/ step} $\downarrow$} \\
\midrule
ReAct      & 0    & 54.3k & 0     & 1.0 & 7.1k  \\
ASI        & 2.3  & 88.3k & 5.4k  & 1.4 & 14.2k \\
A-MEM      & \textbf{2.0}  & 61.5k & \textbf{4.7k}  & \textbf{1.3} & \textbf{9.0k}  \\
NesyProAct & 12.1 & 52.1k & 55.0k & 2.5 & 13.1k \\
\textbf{MemAP} & 5.3 & \textbf{50.3k} & 22.1k & 1.8 & 10.5k \\
\bottomrule
\end{tabular}
\end{revtab}

Reflection and parsing operate at the task level. Per step, MemAP uses $0.36$
reflection calls ($2{,}455$ tokens) and $0.41$ parsing calls ($749$ tokens),
totaling $0.77$ mechanism calls and $3{,}204$ tokens. The policy remains the
main cost (about $70\%$ of the tokens per step); parsing takes about $7\%$
and reflection about $23\%$. Compared with ASI and A-MEM, MemAP makes
$0.4$--$0.5$ more LLM calls per step, with tokens per step between theirs
and latency per task within $4$\,s of theirs. MemAP has the lowest
policy-token consumption among all compared methods: its $50.3$k policy
tokens per task represent reductions of $7.4\%$ over ReAct, $43.0\%$ over
ASI, $18.2\%$ over A-MEM, and $3.5\%$ over NesyProAct. Compared with
NesyProAct, MemAP reduces mechanism-token consumption by $59.8\%$ ($55.0$k
$\rightarrow 22.1$k) and mechanism LLM calls by $56.2\%$ ($12.1 \rightarrow
5.3$).

The latency analysis includes both model-based maintenance and programmatic
execution. Parsing takes $2.04$\,s per task and reflection $3.28$\,s per
task. The programmatic engine, including memory queries, filtering, and
scoring, takes $1.71$\,s per task on CPU, accounting for $5.1\%$ of total
runtime. MemAP's end-to-end latency is $33.44$\,s per task, a $45.4\%$
reduction relative to NesyProAct ($61.19$\,s).
Table~\ref{tab:cost-components} lists the two LLM components of MemAP's
memory; proposing the candidate actions takes $6.9$ calls per task, against
$7.7$ calls for ReAct.

\begin{revtab}
\captionof{table}{\textbf{LLM cost of MemAP's memory components} per task
(WebArena-Lite, GPT-4o).}
\label{tab:cost-components}
\small
\begin{tabular}{lccc}
\toprule
\textbf{MemAP component} & \textbf{LLM calls} & \textbf{Tokens}
& \textbf{Latency (s)} \\
\midrule
Parsing    & 2.8 & 5.17k  & 2.04 \\
Reflection & 2.5 & 16.94k & 3.28 \\
\bottomrule
\end{tabular}
\end{revtab}
\end{revblock}

\subsection{\texorpdfstring{\rev{Sensitivity to Weaker Parser and Reflection Models}}{Sensitivity to Weaker Parser and Reflection Models}}
\label{subsec:weak-models}

\begin{revblock}
In all main experiments, the parser, the proposer, and the reflection agent
use the same backbone (GPT-4o or GPT-5, respectively). To test sensitivity,
we keep the policy at GPT-4o and replace the parser and the reflection agent
with a weaker model (Table~\ref{tab:weak-models}).

\begin{revtab}
\captionof{table}{\textbf{Weaker parser and reflection models} on
WebArena-Lite (policy: GPT-4o).}
\label{tab:weak-models}
\small
\begin{tabular}{llc}
\toprule
\textbf{Parser} & \textbf{Reflection} & \textbf{SR (\%)} \\
\midrule
GPT-4o      & GPT-4o      & \textbf{57.9} \\
GPT-4o-mini & GPT-4o      & 49.1 \\
GPT-4o      & GPT-4o-mini & 54.5 \\
GPT-4o-mini & GPT-4o-mini & 45.5 \\
\bottomrule
\end{tabular}
\end{revtab}

Weaker parser and reflection models reduce performance only moderately. With
both replaced by GPT-4o-mini, MemAP still reaches $45.5\%$, at the level of the strongest baseline
($44.2\%$ for NesyProAct, Table~\ref{tab:cost-e2e}) and above every
ablation that removes a module (at most $40.9\%$,
Table~\ref{tab:ablation_amem}). The parser matters more than reflection
($-8.8$pp against $-3.4$pp). The parser produces the symbolic interface that
every program relies on, so its errors affect each decision directly;
reflection only affects the records written afterwards, and wrong labels can
still be revised by later trajectories.
\end{revblock}

\subsection{\texorpdfstring{\rev{Separate Contributions of $\mathcal{F}_C$ and $\mathcal{F}_V$, and Simple Gating}}{Separate Contributions of F\_C and F\_V, and Simple Gating}}
\label{subsec:gating-factorial}

\begin{revblock}
We report a factorial ablation of $\mathcal{F}_C$ and $\mathcal{F}_V$ on
WebArena-Lite with GPT-4o, together with a simple gating baseline
(Table~\ref{tab:gating-factorial}). $\mathcal{F}_C$ filters out actions
recorded as inadmissible in the same symbolic context; $\mathcal{F}_V$ ranks
the remaining actions by the return of transferable records. The simple gate
uses neither program: it blocks any action that has failed before on the same
page, matched by action type and target element.

\begin{revtab}
\captionof{table}{\textbf{Factorial ablation of the constraint and value
programs, and simple gating} (WebArena-Lite, GPT-4o).}
\label{tab:gating-factorial}
\small
\begin{tabular}{lcccc}
\toprule
\textbf{Variant} & $\mathcal{F}_C$ & $\mathcal{F}_V$ & \textbf{Simple gate}
& \textbf{SR (\%)} \\
\midrule
Full MemAP            & \cmark & \cmark & \xmark & \textbf{57.9} \\
$\mathcal{F}_C$ only  & \cmark & \xmark & \xmark & 40.9 \\
$\mathcal{F}_V$ only  & \xmark & \cmark & \xmark & 34.5 \\
Neither               & \xmark & \xmark & \xmark & 27.3 \\
Simple gating         & \xmark & \xmark & \cmark & 18.2 \\
\bottomrule
\end{tabular}
\end{revtab}

\textbf{Simple gating is not sufficient.} It reaches only $18.2\%$, far
below MemAP ($57.9\%$) and even below the variant with neither program
($27.3\%$). The simple gate ignores the task context and bans an action based
only on the current state, so an action that failed in one task is also
banned in later tasks that need it, and the ban is never lifted.
$\mathcal{F}_C$ is instead conditioned on the symbolic context $u(x)$, so a
failure recorded in one task does not block the action in unrelated tasks.
In addition, reflection adjusts the labels $\ell_j$ in later trajectories, so
a wrong constraint is corrected rather than kept permanently.

\textbf{Both programs contribute, and they are complementary.} Over the
variant with neither program ($27.3\%$), $\mathcal{F}_C$ alone adds $13.6$pp
and $\mathcal{F}_V$ alone $7.2$pp, but together they add $30.6$pp. The two
programs use different parts of the memory for different decisions:
$\mathcal{F}_C$ uses failure experience to decide which actions are
admissible in the current state, and $\mathcal{F}_V$ uses past returns to
decide which admissible action is most promising. With $\mathcal{F}_C$ alone,
the invalid actions are removed, but the choice among the remaining ones
falls back to the LLM's prior. With $\mathcal{F}_V$ alone, the ranking runs
over a candidate set that still contains invalid actions, so effort is spent
on actions that cannot succeed.
\end{revblock}

\subsection{\texorpdfstring{\rev{In-Context Application of the Same Structured Information}}{In-Context Application of the Same Structured Information}}
\label{subsec:incontext}

\begin{revblock}
Memory as Context (Table~\ref{tab:ablation_amem}) changes both the
information given to the model and who applies it. To isolate program
execution, we add controls in which the LLM receives the same structured
information as each program and is explicitly instructed to perform the same
operation in context. All variants use GPT-4o on the same $165$
WebArena-Lite tasks, start from an empty memory, and share every other
component of MemAP.
\begin{itemize}[leftmargin=1.5em, itemsep=1pt, topsep=2pt]
\item \textbf{In-context $\mathcal{F}_C$:} applicable constraints are given
in the proposer prompt as hard rules; the gate is disabled but still
evaluated to count violations.
\item \textbf{In-context $\mathcal{F}_V$, $\mathcal{F}_N$:} the LLM receives
each candidate's retrieved records (outcome and transferability weight) and
the exact scoring and exploit/explore rule, and returns the ranking.
\item \textbf{In-context $\mathcal{F}_C$, $\mathcal{F}_V$, $\mathcal{F}_N$:}
both substitutions.
\end{itemize}

\begin{revtab}
\captionof{table}{\textbf{Executing the programs against instructing the LLM
to apply the same information in context} (WebArena-Lite, GPT-4o).
\emph{Violations}: executed constraint-violating actions over attempted
ones. \emph{Top-1 agreement}: decisions where the LLM ranks first the same
action as the program.}
\label{tab:incontext}
\small
\begin{tabular}{lccc}
\toprule
\textbf{Method} & \textbf{SR (\%)} & \textbf{Violations (\%)}
& \textbf{Top-1 agreement (\%)} \\
\midrule
MemAP (in-context $\mathcal{F}_C$, $\mathcal{F}_V$, $\mathcal{F}_N$)
& 29.1 & 6.3 & 91.7 \\
MemAP (in-context $\mathcal{F}_C$) & 33.9 & 5.7 & 100 \\
MemAP (in-context $\mathcal{F}_V$, $\mathcal{F}_N$) & 50.3 & 0 & 95.9 \\
\textbf{MemAP (full)} & \textbf{57.9} & 0 & 100 \\
\bottomrule
\end{tabular}
\end{revtab}

\textbf{Executing the constraints and action values as programs adds
$28.8$pp over performing them in context} ($57.9\%$ against $29.1\%$).
Compared with Memory as Context ($22.7\%$), providing the structured
information and explicit instructions in context adds $6.4$pp. Executing the
constraints as programs brings the larger gain ($29.1\% \rightarrow 50.3\%$)
and executing the action values a smaller one ($29.1\% \rightarrow 33.9\%$):
an agent that overrides a constraint repeats a failure already recorded,
while a misranked action is still admissible and may succeed.

\textbf{Constraints.} An applicable constraint was active in $54.8\%$ of the
states in which the agent acted. In these states, the instructed agent still
selected a violating action $5.7\%$ of the time, and all of them were
executed; the gate blocks all of them, consistent with the prior-conflict
probe in Table~\ref{tab:repeated-error}.

\textbf{Valuation.} The LLM selects the action chosen by $\mathcal{F}_V$
(exploitation) or $\mathcal{F}_N$ (exploration) in $95.9\%$ of decisions, but
applies the exploit/explore switch as the program does in only $85.8\%$ of
decisions. Its computed scores deviate from the program's $\mathcal{F}_V$ and
$\mathcal{F}_N$ by $0.003$ and $0.077$ on average (absolute error). Such
deviations compound over multi-step tasks; the programs are deterministic
and traceable.

\textbf{Cost.} In-context valuation adds $7.2$ LLM calls and $15.9$\,s of LLM
time per task.
\end{revblock}

\subsection{\texorpdfstring{\rev{Robustness to Incorrect Memory and Repair through Reflection}}{Robustness to Incorrect Memory and Repair through Reflection}}
\label{subsec:poisoning}

\begin{revblock}
Hard gating can amplify memory errors: an incorrect record may suppress a
valid action. We therefore add a poisoning study that corrupts the
model-generated quantities that MemAP's programs consume, namely the parsed
context $u$, the admissibility label $\ell$ and the return $r$ assigned by
the reflection agent, and the learned transferability graph $\mathsf{G}$, and
we measure the resulting loss in success and its recovery through
reflection.

\textbf{Setup.} We evaluate $60$ previously solved WebArena shopping tasks
with $86$ critical decisions, using a $322$-record memory and a
transferability graph over $12$ entity types. Full MemAP and MemAP without
reflection are tested on clean memory and five poisoned variants for three
consecutive rounds with persistent memory. All runs use GPT-4o and the same
evaluator.

\textbf{Poisoning.} Each condition corrupts one quantity at the critical
decisions, turning correct values into wrong ones.
\begin{itemize}[leftmargin=1.5em, itemsep=1pt, topsep=2pt]
\item \textbf{Wrong admissibility ($\ell$).} We flip the label of the memory
record created by the step, i.e., the record of the correct action in the
step's symbolic context, from admissible to inadmissible ($86$ records,
$26.7\%$ of the memory). A valid action is thus attributed as the cause of a
failure.
\item \textbf{Wrong return ($r$).} We flip the return of one genuine record
that supports the correct action of the step from success to failure ($86$
records, $26.7\%$).
\item \textbf{Over-broad context ($u$).} We remove one randomly chosen
attribute--operator predicate from every entity in the parsed context of the
step's memory record ($86$ records, $26.7\%$). The record still covers the
critical decision but now also matches, on average, $1.2$ other contexts.
\item \textbf{Wrong entity type ($u$).} We replace every entity type in the
parsed context of the step's memory record with a randomly chosen type ($86$
records, $26.7\%$). The record no longer matches the critical decision and is
instead retrieved in contexts of unrelated types.
\item \textbf{Wrong transfer ($\mathsf{G}$).} We invert the cells of
$\mathsf{G}$ through which the decision retrieves experience, setting each
weight $w$ to $1-w$ ($28$ distinct cells, $84.8\%$ of the learned cells,
covering $10$ of the $12$ entity types).
\end{itemize}
We verify from the decision logs that $100\%$ of the corrupted items are
activated at their critical decisions (filtering a candidate, entering the
retrieved set, admitting or excluding records through the corrupted cell, or
being excluded from retrieval).

\begin{revtab}
\captionof{table}{\textbf{Task success (\%) under targeted poisoning},
round 1 $\rightarrow$ round 3.}
\label{tab:poisoning}
\small
\setlength{\tabcolsep}{3.5pt}
\resizebox{\linewidth}{!}{
\begin{tabular}{lcccccc}
\toprule
\textbf{Method}
& \shortstack{\textbf{Clean}\\\textbf{memory}}
& \shortstack{\textbf{Wrong}\\\textbf{admissibility ($\ell$)}}
& \shortstack{\textbf{Wrong}\\\textbf{return ($r$)}}
& \shortstack{\textbf{Over-broad}\\\textbf{context ($u$)}}
& \shortstack{\textbf{Wrong entity}\\\textbf{type ($u$)}}
& \shortstack{\textbf{Wrong}\\\textbf{transfer ($\mathsf{G}$)}} \\
\midrule
MemAP w/o Reflection
& $91.7 \rightarrow 90.0$ & $6.7 \rightarrow 6.7$ & $13.3 \rightarrow 30.0$
& $80.0 \rightarrow 81.7$ & $75.0 \rightarrow 66.7$ & $51.7 \rightarrow 53.3$ \\
\textbf{MemAP (full)}
& $98.3 \rightarrow 100.0$ & $23.3 \rightarrow 88.3$ & $48.3 \rightarrow 90.0$
& $86.7 \rightarrow 96.7$ & $83.3 \rightarrow 95.0$ & $61.7 \rightarrow 90.0$ \\
\bottomrule
\end{tabular}
}
\end{revtab}

At the end of a task, the reflection agent can access the context of each
mechanism: the candidates rejected by $\mathcal{F}_C$ and the records that
rejected them, the retrieved records with the cells of $\mathsf{G}$ through
which they were admitted, the raw query and observations stored with each
record, and the observed outcomes. It revises the program state through tool
calls. With clean memory, success is stable across rounds ($98.3\% \rightarrow
100\%$). Every poison lowers round-1 success, by $11.6$--$75.0$pp for full
MemAP. By round 3, full MemAP returns to $88.3$--$96.7\%$ success across the
poisoned conditions, whereas MemAP without reflection remains at
$6.7$--$81.7\%$ (Table~\ref{tab:poisoning}).

\textbf{(1) Wrong admissibility ($\ell$).} Success recovers from $23.3\%$ to
$88.3\%$ with reflection, against $6.7\% \rightarrow 6.7\%$ without it;
$89.5\%$ of the corrupted labels are revised by round 3. The trace shows the
correct action proposed, rejected by the corrupted label, and followed by
failure, so the agent restores the label or places it on probation.

\textbf{(2) Wrong return ($r$).} Success recovers from $48.3\%$ to $90.0\%$
with reflection, against $13.3\% \rightarrow 30.0\%$ without it; $87.2\%$ of
the corrupted returns are revised by round 3. The corrupted record is
retrieved at its decision, and its return contradicts the verifier result and
observation stored with it, so the agent restores the return; correct
outcomes written in later rounds further outweigh it.

\textbf{(3) Over-broad context ($u$).} Success recovers from $86.7\%$ to
$96.7\%$ with reflection, against $80.0\% \rightarrow 81.7\%$ without it; the
other contexts an over-broad record matches fall from $1.2$ to $0.7$ on
average by round 3. When the record is retrieved in a context it does not
apply to and the decision fails, its stored raw query differs from the
current task, so the agent restores the missing predicates.

\textbf{(4) Wrong entity type ($u$).} Success recovers from $83.3\%$ to
$95.0\%$ with reflection, against $75.0\% \rightarrow 66.7\%$ without it;
$92.8\%$ of the retrieved corrupted records are correctly re-typed by round
3. The relabelled record is no longer retrieved at its decision, so the agent
explores, and a successful step is written as a correctly parsed record;
when the corrupted record is retrieved elsewhere, its raw query contradicts
its entity types and the agent restores it.

\textbf{(5) Wrong transfer ($\mathsf{G}$).} Success recovers from $61.7\%$ to
$90.0\%$ with reflection, against $51.7\% \rightarrow 53.3\%$ without it; the
MSE of the used inverted cells to their original values falls from $0.43$ to
$0.14$ by round 3. An inverted cell rarely passes both transferability and
contextual similarity, so retrieval comes back empty and the agent explores;
the outcomes of exploration re-estimate the cell independently of its
corrupted value.

\textbf{Case study: a valid action incorrectly filtered.} In the task
``What is the price range of teeth grinding mouth guard in the One Stop
Market?'', the critical step is clicking ``Search'' after typing the query
into the search box, and the labeling error turns the admissibility of this
click from admissible to inadmissible. In round 1, $\mathcal{F}_C$ therefore
rejects the valid click and the task fails. The reflection agent receives the
rejected click with its record, whose stored observation shows the same click
loading the search results, while the current observation shows the query
already typed, so the click is admissible. It restores the label, and in
round 2 the click passes $\mathcal{F}_C$ and the task succeeds.

These results quantify both the initial sensitivity and the subsequent
recovery. Incorrect memories can suppress valid actions on first exposure,
and reflection substantially reduces the persistence of these errors.
Recovery remains incomplete relative to the clean-memory reference,
identifying residual sensitivity alongside the benefit of revisable program
state.

\textbf{Naturally occurring errors.} We further quantify how often these
errors arise without artificial corruption. We randomly sample $100$ shopping
tasks from the full WebArena benchmark and run MemAP sequentially using
GPT-4o and the same evaluator as the main experiments, with memory and
$\mathsf{G}$ persisting across tasks. We log all parsing outputs and memory
updates, and save the program state after each step and each post-task
reflection. Two annotators independently inspect the logged entries and
$\mathsf{G}$ cell updates using the source queries, recorded actions, page
observations, and verification evidence; a third annotator resolves
disagreements. The two primary annotators spend $4$ person-hours in total.
Confirmed errors are tracked across subsequent versions to assess automatic
repair; human annotations are never fed back into execution.
Table~\ref{tab:error-criteria} gives the criteria and
Table~\ref{tab:error-audit} the results.

\begin{revtab}
\captionof{table}{\textbf{Judgment and repair criteria} for naturally
occurring errors.}
\label{tab:error-criteria}
\footnotesize
\setlength{\tabcolsep}{4pt}
\renewcommand{\arraystretch}{1.1}
\begin{tabularx}{\linewidth}{@{}p{0.2\linewidth}XX@{}}
\toprule
\textbf{Error type} & \textbf{Judgment criterion} & \textbf{Repair criterion} \\
\midrule
Wrong admissibility ($\ell$)
& The label incorrectly forbids a valid action or permits an invalid one in
the recorded context, as established from the page observations.
& Later updates assign the correct label to the same record. \\
Wrong return ($r$)
& The return contradicts the action outcome shown by post-action
observations and verification evidence.
& Later updates correct the same record's return to match the observed
action outcome. \\
Over-broad context ($u$)
& The parsed context omits at least one explicit, decision-relevant
attribute predicate from its source query.
& Later updates restore all omitted decision-relevant predicates. \\
Wrong entity type ($u$)
& The assigned entity type conflicts with the source query's meaning.
& Later updates assign the correct type to the same entity. \\
Wrong transfer ($\mathsf{G}$)
& An updated cell in $\mathsf{G}$ assigns transferability between its source
and target entity types that is inconsistent with the observed task outcomes.
& Later updates move the cell's weight to the correct side of the retrieval
threshold, consistent with the observed task outcomes. \\
\bottomrule
\end{tabularx}
\end{revtab}

\begin{revtab}
\captionof{table}{\textbf{Naturally occurring errors} over $100$ WebArena
shopping tasks: frequency per task and proportion repaired by the end of the
run.}
\label{tab:error-audit}
\small
\begin{tabular}{lcc}
\toprule
\textbf{Error type} & \textbf{Errors / task} $\downarrow$
& \textbf{Repair rate (\%)} $\uparrow$ \\
\midrule
Wrong admissibility ($\ell$) & 0.11 & 81.8 \\
Wrong return ($r$)           & 0.05 & 80.0 \\
Over-broad context ($u$)     & 0.09 & 66.7 \\
Wrong entity type ($u$)      & 0.02 & 100 \\
Wrong transfer ($\mathsf{G}$) & 0.03 & 100 \\
\bottomrule
\end{tabular}
\end{revtab}

Compared with the $1.43$ errors deliberately injected per task in the
poisoning study, individual error types occur $0.02$ to $0.11$ times per
task ($0.30$ in total), and $66.7$--$100\%$ of the errors in each category are repaired by the
end of the run. The poisoning study therefore tests a substantially higher
error burden than observed in ordinary execution, where subsequent updates
correct most naturally occurring errors.
\end{revblock}

\subsection{\texorpdfstring{\rev{Generalization to Open-Ended Tasks on Live Websites}}{Generalization to Open-Ended Tasks on Live Websites}}
\label{subsec:om2w}

\begin{revblock}
To extend the held-out evaluation beyond the $75$ tasks on two websites in
Table~\ref{tab:amazon_transfer}, we evaluate MemAP on the open-ended web
benchmark Online-Mind2Web~\citep{xue2025illusion}, which contains $300$
tasks on $136$ live websites ($80$ easy, $143$ medium, $77$ hard). MemAP
starts from an empty memory and uses the same parser, programs, and prompts
as on WebArena, with GPT-4o as
the backbone, and is scored by the official WebJudge evaluator. The ASI and
NesyProAct results are those reported by \citet{xiang2026nesyproact} under
the same setting (Table~\ref{tab:om2w}).

\begin{revtab}
\captionof{table}{\textbf{Online-Mind2Web} success rate (\%) with GPT-4o
under the official WebJudge evaluator.}
\label{tab:om2w}
\small
\begin{tabular}{lcccc}
\toprule
\textbf{Method} & \textbf{Easy (80)} & \textbf{Medium (143)} & \textbf{Hard (77)}
& \textbf{All (300)} \\
\midrule
ASI        & 30.0 & 14.0 & 5.2 & 16.0 \\
NesyProAct & 51.3 & 24.5 & 6.5 & 27.0 \\
\textbf{MemAP} & \textbf{55.0} & \textbf{32.2} & \textbf{9.1} & \textbf{32.3} \\
\bottomrule
\end{tabular}
\end{revtab}

The effectiveness of MemAP carries over to open-ended tasks on live
websites, with most of its gain in the medium and hard tasks. MemAP is above
both ASI and NesyProAct at every difficulty level. We attribute this to the unit of experience that is reused.
NesyProAct reuses skills, which apply as a whole when their preconditions
match the current state. MemAP reuses single steps matched by symbolic
structure, so it can apply parts of earlier trajectories to a new task
(Figure~\ref{fig:borrowability-scaling} and
Table~\ref{tab:amazon_transfer}). This helps on longer tasks, which are less
likely to be covered by a single skill.

Where the symbolic structure of a page is difficult to identify, few records
match, and MemAP falls back to its base policy with novelty-guided
exploration. Where the action space is large or dynamic, the programs
operate on the candidates of the current step: the base policy proposes a
set of actions on each page and the programs evaluate that set
(\S\ref{sec:programmatic}), so they never enumerate the action space. Our
evaluation remains within web tasks; other environments are left to future
work.
\end{revblock}